\pdfoutput=1
\documentclass[letterpaper]{article}
\usepackage[preprint]{aaai2027}
\usepackage[hyphens]{url}
\usepackage{graphicx}
\usepackage{natbib}
\usepackage{caption}
\usepackage{float}
\usepackage{amsmath}
\usepackage{amssymb}
\usepackage{amsthm}
\usepackage{mathtools}
\usepackage{booktabs}
\usepackage{multirow}
\usepackage{array}
\usepackage{xspace}
\usepackage{xcolor}
\usepackage{tikz}
\usetikzlibrary{arrows.meta,backgrounds,calc,fit,positioning,shapes.geometric}
\newcolumntype{L}[1]{>{\raggedright\arraybackslash}p{#1}}
\newcolumntype{C}[1]{>{\centering\arraybackslash}p{#1}}

\definecolor{EvidenceBlue}{HTML}{3569A8}
\definecolor{EvidenceTeal}{HTML}{16837A}
\definecolor{EvidenceGold}{HTML}{B77914}
\definecolor{EvidenceCoral}{HTML}{B64B4B}
\definecolor{EvidenceInk}{HTML}{263746}
\definecolor{EvidenceSoft}{HTML}{F2F5F7}

\newcommand{\tool}{TranSMT\xspace}
\newcommand{\code}[1]{\texttt{#1}}
\newcommand{\ra}{\ensuremath{\mathsf{replaceAll}}}
\newcommand{\replaceone}{\ensuremath{\mathsf{replace}}}
\newcommand{\contains}{\ensuremath{\mathsf{contains}}}
\newcommand{\len}[1]{\lvert #1\rvert}
\newcommand{\occ}[2]{\#_{#2}(#1)}

\newcommand{\false}{\ensuremath{\mathsf{false}}\xspace}
\newcommand{\sat}{\ensuremath{\mathsf{sat}}\xspace}
\newcommand{\unsat}{\ensuremath{\mathsf{unsat}}\xspace}
\newcommand{\unknown}{\ensuremath{\mathsf{unknown}}\xspace}
\newif\ifextended
\extendedtrue
\newcommand{\extref}[2]{\ifextended#1\else#2\fi}
\providecommand{\EvalTimeout}{1,200}
\providecommand{\EvalTotal}{2,854}
\providecommand{\EvalSmtlibTotal}{2,346}
\providecommand{\EvalSmtlibTransformationShare}{2.2\%}
\providecommand{\EvalSplitTotal}{508}
\providecommand{\EvalSmtcompHard}{520}

\providecommand{\EvalSmtcompAllHard}{549}
\providecommand{\EvalSmtcompHardShare}{94.7\%}
\providecommand{\EvalSmtcompHardSolved}{274}
\providecommand{\EvalSmtcompHardSolvedRate}{52.7\%}

\providecommand{\EvalToolDecided}{2,455}

\providecommand{\EvalNew}{310}
\providecommand{\EvalNewSat}{43}
\providecommand{\EvalNewUnsat}{267}

\providecommand{\EvalUnique}{276}

\providecommand{\EvalNewPcp}{254}
\providecommand{\EvalNewTransducer}{48}

\providecommand{\EvalNewSplit}{8}

\providecommand{\EvalAtOneTool}{2,387}
\providecommand{\EvalAtOneBase}{2,065}
\providecommand{\EvalAtSixtyTool}{2,448}
\providecommand{\EvalAtSixtyBase}{2,132}

\providecommand{\ExpZThreeVersion}{5.0.0}
\providecommand{\ExpCvcFiveVersion}{1.3.5.dev}
\providecommand{\ExpOstrichVersion}{2.0.1}
\providecommand{\ExpNoodlerVersion}{4.16.0}
\providecommand{\ExpTranSmtVersion}{4.16.0-based TranSMT}

\providecommand{\FinalBaseDecided}{2,145}
\providecommand{\FinalBaseRate}{75.2\%}

\providecommand{\FinalToolDecided}{2,455}
\providecommand{\FinalToolRate}{86.0\%}

\providecommand{\FinalHostCommon}{2,145}
\providecommand{\FinalToolHostCommonMean}{0.775}
\providecommand{\FinalHostCommonMean}{1.761}
\providecommand{\FinalDecisionGain}{310}
\providecommand{\FinalKnownSatInstances}{200}

\providecommand{\FinalKnownSatToolSat}{0}
\providecommand{\FinalKnownSatToolUnsat}{0}
\providecommand{\FinalKnownSatToolUnknown}{200}

\providecommand{\FinalFlowValidationWords}{21,092}
\providecommand{\FinalFlowValidationViolations}{0}
\providecommand{\FinalOutputValidationInstances}{200}
\providecommand{\FinalOutputValidationViolations}{0}
\providecommand{\FinalPcpAgreementInstances}{500}
\providecommand{\FinalPcpAgreementSameResult}{500}

\providecommand{\FinalPcpAgreementDisagreements}{0}

\providecommand{\EvalValidationUnique}{276}
\providecommand{\EvalValidationSat}{15}
\providecommand{\EvalValidationUnsat}{261}

\newtheorem{definition}{Definition}
\newtheorem{theorem}{Theorem}
\newtheorem{lemma}{Lemma}
\newtheorem{proposition}{Proposition}
\theoremstyle{definition}
\newtheorem{example}{Example}

\title{\tool: Joint Semantic Reasoning for String Transformation Constraints}
\newcommand{\corrauth}{\ifx\thanks\relax\textsuperscript{*}\else\thanks{Corresponding authors.}\fi}
\newcommand{\corrauthmark}{\ifx\thanks\relax\textsuperscript{*}\else\footnotemark[1]\fi}
\author{
  Rui Han\textsuperscript{\rm 1,\rm 2,\rm 3},
  Jiangnan Li\textsuperscript{\rm 3,\rm 4},
  Ziheng Wang\textsuperscript{\rm 1},
  Fuqi Jia\textsuperscript{\rm 2,\rm 3},
  Feifei Ma\textsuperscript{\rm 3,\rm 4}\corrauth,
  Jian Zhang\textsuperscript{\rm 1,\rm 3,\rm 4}\corrauthmark
}
\affiliations{
  \textsuperscript{\rm 1}Hangzhou Institute for Advanced Study, University of Chinese Academy of Sciences, Hangzhou, China\\
  \textsuperscript{\rm 2}Key Laboratory of System Software (Chinese Academy of Sciences), Beijing, China\\
  \textsuperscript{\rm 3}Institute of Software, Chinese Academy of Sciences, Beijing, China\\
  \textsuperscript{\rm 4}University of Chinese Academy of Sciences, Beijing, China\\
  \{hanrui, maff, zj\}@ios.ac.cn
}

\begin{document}
\maketitle

\begin{abstract}
SMT string solvers support symbolic execution, security analysis, and program verification, where inputs undergo operations such as replacement, encoding, sanitization, parsing, and splitting.  Many resulting formulas relate original inputs, intermediate strings, and final outputs across several string transformations.  Existing procedures are effective for supported fragments or isolated operations, yet miss facts that emerge only when relations across multiple transformation paths interact with content or length constraints; no single atom necessarily exposes the contradiction.  We present joint semantic reasoning that derives atom-level summaries, composes them along transformation paths, and joins the resulting relations with formula-level side constraints.  A guarded semantic contract records each candidate's active premises, semantic result class, and permitted solver action so exact rewrites, consequences, refutations, and witnesses can be used together soundly in DPLL(\(T\))-based solving.  We implement the approach in \tool and evaluate it on \EvalTotal{} formulas spanning SMT-COMP 2025 and fixed-index split-constraint benchmarks.  \tool solves \EvalToolDecided{} formulas, \EvalNew{} more than its Z3-Noodler host without losing any host-solved instance.  Of these additional decisions, \EvalNewPcp{} are on hard Post Correspondence Problem (PCP) benchmarks, \EvalNewTransducer{} are on Transducer+ formulas, and \EvalNewSplit{} are on constructed split benchmarks.  \tool also solves \EvalUnique{} formulas missed by all four default baselines.
\end{abstract}

\begin{links}
  \link{Code \& Data}{https://github.com/Ailuras/TranSMT}
\end{links}
\section{Introduction}

SMT string constraints arise in symbolic execution, security analysis, and program verification, where inputs undergo operations such as replacement, encoding, sanitization, parsing, and splitting \citep{Ruan2008StrGen,Kiezun2009Hampi,Saxena2010Kaluza,Trinh2014S3,Lin2016Transducers,Chen2019Ostrich,Amadini2023Survey,Zhang2025StriCTBj}.  A \emph{string transformation} is a string-valued function with one designated source input and any remaining arguments treated as parameters.  Program analyses relate original inputs, intermediate strings, and final outputs, and relational checks compare two processing pipelines or test idempotence.  Solving these formulas requires SMT reasoning that connects values across several transformations rather than interpreting each operation in isolation.

Existing SMT string solvers combine DPLL(\(T\)) search \citep{Nieuwenhuis2006DPLL} with automata-based regular-language reasoning, word-equation simplification, string-length arithmetic, high-level semantic abstractions, and lazy reductions \citep{Yu2010Stranger,Liang2014DPLL,Berzish2017Z3str3,Reynolds2017Context,Reynolds2019HighLevel,Mora2021Z3str4,Notzli2022Lazier}.  Many procedures model transformations via finite-state transducers and propagate regular constraints through them; others regain decidability by restricting output dependencies or targeting specific regex-dependent functions \citep{Lin2016Transducers,Chen2018ReplaceAll,Holik2018Sloth,Abdulla2019ChainFree,Chen2022PSST}.  OSTRICH and Z3-Noodler realize these techniques through automata propagation, stabilization, and direct transducer reasoning \citep{Chen2019Ostrich,Hague2025Ostrich2,Chen2024Noodler,Chocholaty2025Noodler,Hague2025RCP,Chocholaty2026Stabilization}.

These procedures work well when an entire formula fits a supported fragment or when transformations reduce independently \citep{Chen2018ReplaceAll,Chen2022PSST,Hague2025RCP}.  Difficulty arises when the decisive fact is distributed across several transformation atoms.  Consider two replacement pipelines starting from the same input: simplifying each replacement alone need not show that the composed paths yield equal endpoints, and a contradiction may appear only after that equality joins a containment or length constraint elsewhere in the formula.  No single atom is inconsistent, yet the overall dependency structure may lie outside specialized decision procedures.  DPLL(\(T\)) can exploit such cross-operation lemmas once exposed; the challenge is deriving them soundly from active transformations and side constraints.

Our central observation is that local semantics become substantially stronger when preserved and composed across related active atoms.  Individual transformations yield exact identities or guarded length and content summaries, composed paths relate distant endpoints, and formula-level analysis joins these facts with side constraints to expose lemmas, conflicts, and bounded witnesses even when no single procedure decides the full formula.

We develop joint semantic reasoning over active transformation atoms.  We focus on global replacement because it is both practically prevalent and solver-critical: \EvalSmtcompHardShare{} (\EvalSmtcompHard/\EvalSmtcompAllHard) of the SMT-COMP~2025 non-incremental string formulas unresolved by all four default baselines contain global replacement.  Atom-level analysis extracts exact replacement identities and guarded length and content summaries; path-level analysis equates composed homomorphisms; and formula-level analysis joins these relations with side constraints to derive guarded consequences, necessary abstractions for \unsat, or sufficient witness restrictions for \sat.  A guarded semantic contract records each candidate's active support, semantic class, and permitted solver action so heterogeneous analyses compose soundly in DPLL(\(T\)).

We evaluate our Z3-Noodler implementation on \EvalSmtlibTotal{} SMT-COMP~2025 formulas \citep{SMTLIB2025Benchmarks} and \EvalSplitTotal{} fixed-index, quantifier-free split formulas \citep{Han2026SplitSMT}.  \tool solves \EvalToolDecided{} of \EvalTotal{} formulas, \EvalNew{} more than its host with zero regressions. It solves \EvalUnique{} formulas missed by the four default baselines (274 after adding OSTRICH's portfolio to these baselines).  Gains concentrate in the Post Correspondence Problem (PCP) \citep{Post1946PCP} and Transducer+ families, with eight additional Split refutations.

This paper makes three contributions:
\begin{enumerate}
\item A guarded semantic contract tracking active premises, auxiliary projections, semantic classes, and permitted actions so incomplete analyses compose soundly.
\item A three-level joint analysis over transformation graphs that combines atom- and path-level relations with bounded \sat witnesses and a bounded-order factor-flow abstraction for \unsat.
\item A prototype tool built on top of Z3-Noodler, evaluated on \EvalTotal{} formulas, solving \EvalNew{} more with zero regressions and \EvalUnique{} cases missed by all four default baselines.
\end{enumerate}

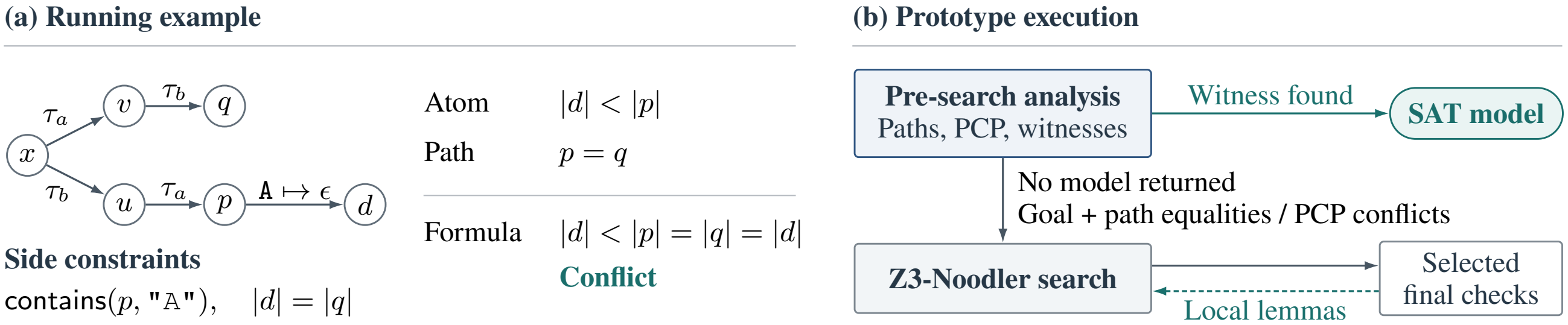
\begin{figure*}[!t]
\centering
\begin{tikzpicture}[
    x=1cm,
    y=1cm,
    font=\footnotesize,
    label text/.style={anchor=base west, inner sep=0pt},
    heading/.style={label text, font=\footnotesize\bfseries, text=EvidenceInk},
    action/.style={label text, text=EvidenceTeal!72!EvidenceInk},
    rule/.style={draw=EvidenceInk!32, line width=0.45pt},
    flow/.style={-{Latex[length=1.55mm,width=1.0mm]}, draw=EvidenceInk!85,
                 line width=0.60pt},
    term/.style={circle, draw=EvidenceInk!72, line width=0.55pt,
                 minimum size=4.5mm, inner sep=0pt},
    edge label/.style={inner sep=1.5pt}
]

\node[heading] at (0,0) {(a) Running example};
\draw[rule] (0,-0.22) -- (8.68,-0.22);

\node[term] (source) at (0.26,-1.42) {\(x\)};
\node[term] (first-a) at (1.32,-0.88) {\(v\)};
\node[term] (first-b) at (1.32,-1.96) {\(u\)};
\node[term] (upper-end) at (2.42,-0.88) {\(q\)};
\node[term] (lower-end) at (2.42,-1.96) {\(p\)};
\node[term] (deleted) at (3.96,-1.96) {\(d\)};
\draw[flow] (source) -- node[edge label,above left] {\(\tau_a\)} (first-a);
\draw[flow] (source) -- node[edge label,below left] {\(\tau_b\)} (first-b);
\draw[flow] (first-a) -- node[edge label,above] {\(\tau_b\)} (upper-end);
\draw[flow] (first-b) -- node[edge label,above] {\(\tau_a\)} (lower-end);
\draw[flow] (lower-end) -- node[edge label,above] {\(\mathtt{A}\mapsto\epsilon\)} (deleted);

\node[heading] at (0,-2.66) {Side constraints};
\node[label text] at (0,-3.11) {\(\contains(p,\texttt{"A"}),\quad \len d=\len q\)};

\node[label text] at (4.60,-0.94) {Atom};
\node[label text] at (6.08,-0.94) {\(\len d<\len p\)};
\node[label text] at (4.60,-1.48) {Path};
\node[label text] at (6.08,-1.48) {\(p=q\)};
\draw[rule] (4.60,-1.86) -- (8.68,-1.86);
\node[label text] at (4.60,-2.36) {Formula};
\node[label text] at (6.08,-2.36) {\(\len d<\len p=\len q=\len d\)};
\node[action,font=\footnotesize\bfseries] at (6.08,-2.86) {Conflict};

\node[heading] at (9.30,0) {(b) Prototype execution};
\draw[rule] (9.30,-0.22) -- (17.08,-0.22);

\begin{scope}[
    process/.style={draw=EvidenceInk!60, fill=EvidenceSoft, text=EvidenceInk,
                    rounded corners=1.25pt, line width=0.55pt, align=center,
                    inner xsep=2.0mm, inner ysep=1.2mm, minimum height=7.6mm},
    main process/.style={process, minimum width=3.25cm},
    evidence flow/.style={flow, draw=EvidenceTeal!75!EvidenceInk},
    evidence label/.style={edge label, text=EvidenceTeal!75!EvidenceInk}
]
    \node[main process,minimum height=9.6mm,
          draw=EvidenceBlue!60!EvidenceInk,fill=EvidenceBlue!8] (presearch) at (10.95,-0.96)
        {\textbf{Pre-search analysis}\\Paths, PCP, witnesses};
    \node[process,rounded corners=2.8mm,minimum height=5.6mm,minimum width=1.88cm,
          draw=EvidenceTeal!75!EvidenceInk,fill=EvidenceTeal!9,text=EvidenceTeal!72!EvidenceInk]
        (sat-model) at (16.14,-0.96) {\textbf{SAT model}};
    \node[main process] (search) at (10.95,-2.77) {\textbf{Z3-Noodler search}};
    \node[process,fill=white,minimum width=2.00cm] (final-check) at (16.08,-2.77)
        {Selected\\final checks};

    \draw[evidence flow] (presearch.east) --
        node[evidence label,above=1pt] {Witness found} (sat-model.west);
    \draw[flow] (presearch.south) --
        node[edge label,right=1mm,align=left]
            {No model returned\\Goal + path equalities / PCP conflicts}
        (search.north);
    \draw[flow] ([yshift=1.4mm]search.east) -- ([yshift=1.4mm]final-check.west);
    \draw[evidence flow,dash pattern=on 1.6pt off 1.0pt] ([yshift=-1.4mm]final-check.west) --
        node[evidence label,below=1pt] {Local lemmas} ([yshift=-1.4mm]search.east);
\end{scope}

\end{tikzpicture}
\caption{(a) Atom- and path-level facts combine with side constraints to yield a conflict.
(b) The prototype runs pre-search analyses and can add local lemmas at selected final checks.
Table~\ref{tab:semantic-contract} gives the conditions for each solver action.}
\label{fig:evidence-overview}
\end{figure*}

\section{Preliminaries}
\label{sec:preliminaries}

\subsection{SMT Syntax}

An SMT formula is built from well-sorted terms and theory predicates.  A \emph{term} denotes a value in its sort and is a variable, a constant, or a well-sorted application of a theory function.  An \emph{atom}, or atomic formula, is an equality between terms of the same sort or a theory predicate applied to terms.  A \emph{literal} is an atom or its negation.  A quantifier-free \emph{formula} is generated by
\[
\varphi ::= \alpha
  \mid \neg\varphi
  \mid \varphi\wedge\varphi
  \mid \varphi\vee\varphi ,
\]
where \(\alpha\) ranges over atoms.  For example, \(x\) and \(\len x\) are terms of string and integer sort, respectively.  The expressions \(x=y\) and \(\len x<\len y\) are atoms, and their conjunction is a formula.

For a formula \(F(\vec x)\), the tuple \(\vec x\) lists all of its free variables.  An \emph{assignment} \(\nu_{\vec x}\) maps each variable in \(\vec x\) to a value of its sort.  We write \(\nu_{\vec x}\models_{\mathcal T}F\) when \(F\) holds under this assignment in the background theory \(\mathcal T\).

\begin{definition}[SMT problem]
Given a background theory \(\mathcal T\) and a formula \(\Phi\), the SMT problem asks whether there exists a \(\mathcal T\)-model \(\mathcal M\) such that \(\mathcal M\models\Phi\).  If such a model exists, \(\Phi\) is \(\mathcal T\)-satisfiable; otherwise, it is \(\mathcal T\)-unsatisfiable.
\end{definition}

In DPLL(\(T\)), the Boolean engine assigns truth values to atoms propositionally, while theory solvers check the resulting active literals for consistency and derive theory consequences.  Conflicts and consequences return to the Boolean engine as theory lemmas.  The interaction continues until a propositionally satisfying assignment is also theory-consistent or the Boolean search exhausts all assignments.

\subsection{String Transformations}

\begin{definition}[String constraint]
Let \(\Sigma\) be a finite alphabet, \(\Sigma^\ast\) the set of finite words, and \(\epsilon\) the empty word.  A string term is a term of sort \(\mathsf{String}\), interpreted over \(\Sigma^\ast\).  A \emph{string constraint} is a quantifier-free formula whose atoms include string equalities \(s_1=s_2\), regular-language memberships \(s\in L(\mathcal A)\), applications of string predicates, and associated cross-theory atoms such as \(\len{s_1}<\len{s_2}\).
\end{definition}

We focus on replacement operations, which locate a pattern and substitute another string, potentially changing both content and length.  For string terms \(s,p,r\), \(\replaceone(s,p,r)\) replaces the first occurrence of \(p\) in \(s\) with \(r\), whereas \(\ra(s,p,r)\) replaces all non-overlapping occurrences from left to right.  If \(p=\epsilon\), the former yields \(r\cdot s\), while the latter leaves \(s\) unchanged.  These operations instantiate the following general notion.

\begin{definition}[String transformation]
A \emph{string transformation} is a mapping \(\tau:\Sigma^\ast\to\Sigma^\ast\) denoted by a string-valued SMT operation with one designated input.  An equality \(t=\tau(s)\) is a \emph{transformation atom}, and as an unnegated literal we call it a \emph{positive transformation literal}.  A finite-state transducer \(T\) realizes \(\tau\) if \(T(s)=\tau(s)\) for every \(s\).
\end{definition}

For fixed \(p,r\in\Sigma^\ast\), the transducer \(T_{p,r}\) realizes the replacement transformation: \(T_{p,r}(s)=R(s,p,r)\), where \(R(s,p,r)=\ra(s,p,r)\).

\subsection{Projection and Approximation}

Let \(F(\vec x)\) be a source formula and \(Q(\vec x,\vec z)\) a formula derived from it, where \(\vec z\) is a tuple of fresh variables disjoint from \(\vec x\).  We call \(\vec x\) the \emph{observable variables} and \(\vec z\) the \emph{auxiliary variables}.  Only assignments to \(\vec x\) are compared.
The observable models of \(F\) and the projection of \(Q\) onto \(\vec x\) are
\begin{equation*}
\begin{aligned}
\mathcal M_{\vec x}(F)
&=\{\nu_{\vec x}\mid
  \nu_{\vec x}\models_{\mathcal T}F\},\\
\mathcal P_{\vec x}(Q)
&=\{\nu_{\vec x}\mid
  \exists\nu_{\vec z}.\,
  (\nu_{\vec x},\nu_{\vec z})\models_{\mathcal T}Q\},
\end{aligned}
\end{equation*}
where \((\nu_{\vec x},\nu_{\vec z})\) denotes the combined assignment that maps \(\vec x\) by \(\nu_{\vec x}\) and \(\vec z\) by \(\nu_{\vec z}\).  Projection existentially hides \(\vec z\), so both sets contain assignments to \(\vec x\) and can be compared directly.

\begin{definition}[Semantic approximation]
Relative to \(F\), the derived formula \(Q\) is \emph{exact} if
\(\mathcal P_{\vec x}(Q)=\mathcal M_{\vec x}(F)\), a
\emph{necessary abstraction}, or \emph{over-approximation}, if
\(\mathcal M_{\vec x}(F)\subseteq\mathcal P_{\vec x}(Q)\), and a
\emph{sufficient restriction}, or \emph{under-approximation}, if
\(\mathcal P_{\vec x}(Q)\subseteq\mathcal M_{\vec x}(F)\).
\end{definition}

A model of a sufficient restriction proves the source \sat, whereas proving a necessary abstraction \unsat proves the source \unsat.  An exact result supports both directions.

\begin{example}
\label{ex:projection-approximation}
Consider a deletion constraint \(F_{\mathsf{del}}\) and two derived formulas, where \(x,y\) are observable variables and \(z\) is an auxiliary variable:
\begin{equation*}
\begin{aligned}
F_{\mathsf{del}}(x,y) &\equiv
  y=R(x,\texttt{"a"},\epsilon)
  \wedge \contains(x,\texttt{"a"}),\\
Q_{\mathsf{over}}(x,y) &\equiv \len y<\len x,\\
Q_{\mathsf{under}}(x,y,z) &\equiv
  x=z\cdot\texttt{"a"} \wedge y=z\\
  &\phantom{{}\equiv{}}\wedge \neg\contains(z,\texttt{"a"}) .
\end{aligned}
\end{equation*}
Because \(F_{\mathsf{del}}\) deletes at least one \texttt{"a"}, every source model satisfies \(Q_{\mathsf{over}}\).  The inclusion is strict: \(x=\texttt{"ab"},y=\epsilon\) satisfies \(Q_{\mathsf{over}}\) but not \(F_{\mathsf{del}}\).  Thus \(Q_{\mathsf{over}}\) is a necessary abstraction.  Conversely, \(Q_{\mathsf{under}}\) writes \(x=z\cdot\texttt{"a"}\) with no \texttt{"a"} in \(z\) and sets \(y=z\).  Deletion therefore maps \(x\) to \(y\), making \(Q_{\mathsf{under}}\) a sufficient restriction after \(z\) is hidden.  For example, \(z=\texttt{"b"}\) witnesses \(x=\texttt{"ba"},y=\texttt{"b"}\).
\end{example}

\section{Methodology}
\label{sec:methodology}

We illustrate the approach on a motivating example, formalize its guarded framework and DPLL(\(T\)) integration, and then present its atom-, path-, and formula-level analyses.

\subsection{Motivating Example}

Let \(\texttt{a},\texttt{b},\texttt{A},\texttt{B}\) be pairwise distinct characters, and define \(\tau_a(s)=R(s,\texttt{"a"},\texttt{"A"})\) and \(\tau_b(s)=R(s,\texttt{"b"},\texttt{"B"})\).  Suppressing intermediate terms via composition, consider the active conjunction:
\begin{equation}
\label{eq:running}
\begin{aligned}
\Phi_{\mathsf{run}}\equiv{}&
p=(\tau_a\circ\tau_b)(x)
\wedge q=(\tau_b\circ\tau_a)(x)\\
&{}\wedge\contains(p,\texttt{"A"})
\wedge d=R(p,\texttt{"A"},\epsilon)\\
&{}\wedge\len d=\len q .
\end{aligned}
\end{equation}
No single atom is inconsistent.  First, the deletion \(d=R(p,\texttt{"A"},\epsilon)\) together with \(\contains(p,\texttt{"A"})\) entails \(\len d<\len p\).  Second, because \(\tau_a\) and \(\tau_b\) commute on every string, composing the two transformation paths from \(x\) derives the endpoint equality \(p=q\).  Third, joining \(\len d<\len p\) and \(p=q\) with the side constraint \(\len d=\len q\) yields \(\len d<\len p=\len q=\len d\), proving \(\Phi_{\mathsf{run}}\) \unsat.

The example highlights our core mechanism: individual atoms yield local length or content relations, composed paths relate distant endpoints, and conflicts emerge when both are joined with side constraints.

\subsection{Joint Reasoning Framework}

We organize related literals into a transformation graph and use a guarded semantic contract to determine how each derived result can be used.

\paragraph{Transformation graphs.}
Let \(\Phi(\vec x)\) be the input formula, \(F(\vec x)\) the current solver goal (initially \(F=\Phi\)), and \(\mathcal A\) the active literals at a DPLL(\(T\)) state.  The \emph{active transformation graph} \(G_{\mathcal A}=(V_{\mathcal A},E_{\mathcal A})\) is a directed multigraph over string terms appearing in positive transformation literals of \(\mathcal A\).  Each positive literal \(t=\tau(s)\in\mathcal A\) induces a directed edge \(s\xrightarrow{\tau}t\).  We partition \(G_{\mathcal A}\) into \emph{connected components} by ignoring edge directions.  For each component, its finite \emph{component support} \(L\subseteq\mathcal A\) collects the component's positive transformation literals together with all side literals (equalities, length comparisons, containment, and membership predicates) that mention or relate its vertices.  Writing \(B=\bigwedge_{\ell\in L}\ell\) for the component guard, \(G_B=(V,E_B)\) denotes the induced component subgraph and \(D_B\) its side-literal set.

\begin{definition}[Transformation path]
A \emph{transformation path} in \(G_B\) is a finite directed edge sequence
\[
\pi:\quad x_0\xrightarrow{\tau_1}x_1\xrightarrow{\tau_2}\cdots\xrightarrow{\tau_k}x_k .
\]
It denotes the composed mapping \(H_\pi=\tau_k\circ\cdots\circ\tau_1\) and the endpoint relation \(x_k=H_\pi(x_0)\).  Its edge support is the conjunction of the positive transformation literals along \(\pi\).
\end{definition}

In Equation~\eqref{eq:running}, \(G_B\) contains the two paths from \(x\) to \(p\) and \(q\) plus the deletion edge \(p\to d\), while \(D_B\) holds \(\contains(p,\texttt{"A"})\) and \(\len d=\len q\).  Figure~\ref{fig:evidence-overview} traces the conflict and shows where the prototype invokes its analyses.

\paragraph{Candidates, guards, and DPLL(\(T\)) integration.}
A \emph{candidate} is a derived formula \(Q\) annotated with a semantic result class from Table~\ref{tab:semantic-contract} and a result-specific support guard \(B_c=\bigwedge_{\ell\in L_c}\ell\), where \(L_c\subseteq L\) contains only the active literals used in deriving \(Q\) (and \(B_c=\top\) when unconditional).  A \emph{component solver} is an auxiliary SMT invocation used to check a sufficient restriction or necessary abstraction (either DPLL(\(T\)) on a restricted string query or a QF\_LIA solver on arithmetic constraints).

A candidate is admissible when it satisfies its declared relation in Table~\ref{tab:semantic-contract} with \(B=B_c\) and \(S_B=\mathcal M_{\vec x}(F\wedge B)\).  Exact and consequence candidates introduce no auxiliary variables, whereas necessary and sufficient candidates hide auxiliary variables via \(\mathcal P_{\vec x}\).  While the SAT/UNSAT transfer directions follow standard under- and over-approximation, our framework tracks per-candidate premises \(B_c\) and auxiliary projections so heterogeneous cross-transformation analyses compose soundly.  The prototype runs path equality, PCP refutation, and witness checks in a tactic-level pass over the assertions before the main search. The pass adds path equalities and PCP conflicts to the goal and can return a model from a successful witness check. Z3-Noodler can add local lemmas at selected final checks and use the added clauses for propagation and conflict analysis.

\begin{table}[t]
\centering
\footnotesize
\setlength{\tabcolsep}{3pt}
\renewcommand{\arraystretch}{1.08}
\begin{tabular}{@{}lll@{}}
\toprule
\textbf{Result class} & \textbf{Required relation} & \textbf{Sound solver action} \\
\midrule
Exact       & \(\mathcal M_{\vec x}(Q)=\mathcal M_{\vec x}(F)\) & replace \(F\) by \(Q\) \\
Consequence & \(F\wedge B\Rightarrow Q\)                        & learn \(B\Rightarrow Q\) \\
Necessary   & \(S_B\subseteq\mathcal P_{\vec x}(Q)\)            & if \(Q\) \unsat, learn \(\neg B\) \\
Sufficient  & \(\mathcal P_{\vec x}(Q)\subseteq S_B\)           & if \(Q\) \sat, return model of \(F\) \\
\bottomrule
\end{tabular}
\caption{Semantic contract for derived candidates, with \(B=B_c\) and \(S_B=\mathcal M_{\vec x}(F\wedge B)\).}
\label{tab:semantic-contract}
\end{table}

\begin{theorem}[Sound integration]
\label{thm:safe-consumption}
If every analysis satisfies its declared semantic relation, every component solver returns sound verdicts on its submitted goal, and the solver performs only the sound actions in Table~\ref{tab:semantic-contract}, then every terminal verdict of a finite run is sound for \(\Phi\).
\end{theorem}

\begin{proof}[Proof sketch]
We maintain \(\mathcal M_{\vec x}(F)=\mathcal M_{\vec x}(\Phi)\): exact rewrites and guarded consequences preserve all models of \(F\), necessary refutations rule out only infeasible \(B_c\), and sufficient restrictions project models into \(S_{B_c}\subseteq\mathcal M_{\vec x}(F)\).  The full proof is in \extref{Appendix~A}{the extended version}.
\end{proof}

\subsection{Atom- and Path-Level Relations}

Atom-level reasoning extracts local facts from individual transformation edges, while path-level reasoning composes mappings along directed paths to relate distant endpoints.

\paragraph{Atom-level rewrites and summaries.}
Fixed-point replacement admits a direct equivalence:
\begin{lemma}[Replacement fixed points]
\label{lem:ra-fixed}
For arbitrary string terms \(s,p,r\),
\[
s=R(s,p,r)
\;\Longleftrightarrow\;
p=\epsilon \;\vee\; \neg\contains(s,p) \;\vee\; p=r.
\]
\end{lemma}
Because this equivalence holds under every assignment, substituting the right-hand side for an occurrence of \(s=R(s,p,r)\) preserves \(\mathcal M_{\vec x}(F)\).  This rewrite therefore satisfies the Exact condition in Table~\ref{tab:semantic-contract} without fresh variables.

For guarded consequences, if left-to-right, non-overlapping replacement selects \(n\) occurrences of a nonempty pattern \(p\), then \(\len{R(s,p,r)}=\len s+n(\len r-\len p)\).  \tool exploits this relation via length monotonicity without introducing an occurrence-count variable \(n\).  Deleting a single character \(\gamma\) yields the exact identity
\begin{equation}
\label{eq:deletion}
\len s-\len{R(s,\gamma,\epsilon)}=\occ{s}{\gamma},
\end{equation}
where \(\occ{s}{\gamma}\) counts occurrences of \(\gamma\) in \(s\).  Content summaries provide two guarded implications with distinct pattern preconditions (requiring \(\len\gamma=1\) in the first and \(p\neq\epsilon\) in the second):
\begin{align*}
\neg\contains(r,\gamma)
&\Rightarrow\neg\contains(R(s,\gamma,r),\gamma),\\
\contains(s,p)\wedge r\neq\epsilon
&\Rightarrow\contains(R(s,p,r),r).
\end{align*}
The single-character precondition \(\len\gamma=1\) in the first rule is essential: for longer patterns, unchanged text and the inserted replacement can re-form the pattern (e.g., \(R(\texttt{"aab"},\texttt{"ab"},\texttt{"b"})=\texttt{"ab"}\)).  The second holds for any nonempty pattern \(p\).  Each derived consequence keeps its active premises in \(B_c\).  In Equation~\eqref{eq:running}, Equation~\eqref{eq:deletion} with \(\gamma=\texttt{"A"}\) and \(\contains(p,\texttt{"A"})\) yield \(\len d<\len p\).

\paragraph{Path-level homomorphism equality.}
A replacement with a literal single-character pattern defines a monoid homomorphism on \(\Sigma^\ast\).  For two directed paths from a shared source with composite homomorphisms \(H_1,H_2\) and combined literal pattern alphabet \(\Gamma\):
\begin{lemma}[Path equality]
\label{lem:path-equality}
\[
\bigwedge_{\gamma\in\Gamma}H_1(\gamma)=H_2(\gamma)
\;\Longrightarrow\;
\forall s\in\Sigma^\ast.\ H_1(s)=H_2(s).
\]
\end{lemma}
Characters outside \(\Gamma\) are fixed by both maps, so checking finitely many generator images directly establishes \(H_1=H_2\) without building composed transducers.  In Equation~\eqref{eq:running}, \(\tau_a\circ\tau_b\) and \(\tau_b\circ\tau_a\) agree on \(\{\texttt{a},\texttt{b}\}\) and thus entail the guarded endpoint equality \(p=q\).

\subsection{Formula-Level Joint Reasoning}

Formula-level analysis joins atom- and path-level summaries with \(D_B\).  It first checks for direct consequences or conflicts: in Equation~\eqref{eq:running}, combining \(\len d<\len p\) and \(p=q\) with \(\len d=\len q\in D_B\) closes the conflict immediately.  Otherwise, \tool invokes two complementary formula-level analyses: sufficient restrictions to find \sat witnesses and necessary abstractions to refute \unsat branches.  For \(E\) output equalities and witness budget \(K\), each pass selects at most one shared-source path pair per equality and checks at most \(K\) witness assignments, so each pass performs \(O(E+K)\) candidate checks.

\paragraph{Witnesses from sufficient restrictions.}
\tool recognizes two constraint structures for concrete witness generation: (i)~\emph{separator-count structures}, which expose literal separators, inferred occurrence counts, length bounds, and \(\contains\) substrings; and (ii)~\emph{literal-transformation structures}, which link a source variable through literal replacement rules.  To build the candidate word set \(W\), \tool extracts short words from separators and counts or from constant patterns and replacements, and expands patterns by reversing one replacement step (one-step inverse images).  To rank candidates from replacement rules, it prioritizes edges whose patterns or replacements match or contain those of other edges, deduplicates the resulting words, filters to \(\len w\leq32\), and retains at most \(K=16\) bindings \(x=w\).  For each binding, \tool substitutes \(x=w\), simplifies the formula, and checks a strengthening \(K_w\Rightarrow F\wedge B_c\wedge(x=w)\) with the DPLL(\(T\)) component solver.  A \sat model witnesses \(F\); an \unsat or \unknown result rejects only \(w\).

\begin{example}[Witness from a sufficient restriction]
\label{ex:unescape-witness}
Let \(U(s)=R(s,\texttt{"\&amp;"},\texttt{"\&"})\) and \(F_{\mathsf{wit}}\equiv U(U(x))\neq U(x)\).  Reversing one replacement substitutes \texttt{"\&"} inside \texttt{"\&amp;"} by \texttt{"\&amp;"} to form the candidate \(w=\texttt{"\&amp;amp;"}\).  Since \(U(w)=\texttt{"\&amp;"}\) while \(U(U(w))=\texttt{"\&"}\), the restriction \(K_w=F_{\mathsf{wit}}\wedge(x=w)\) is \sat and witnesses \(F_{\mathsf{wit}}\).
\end{example}

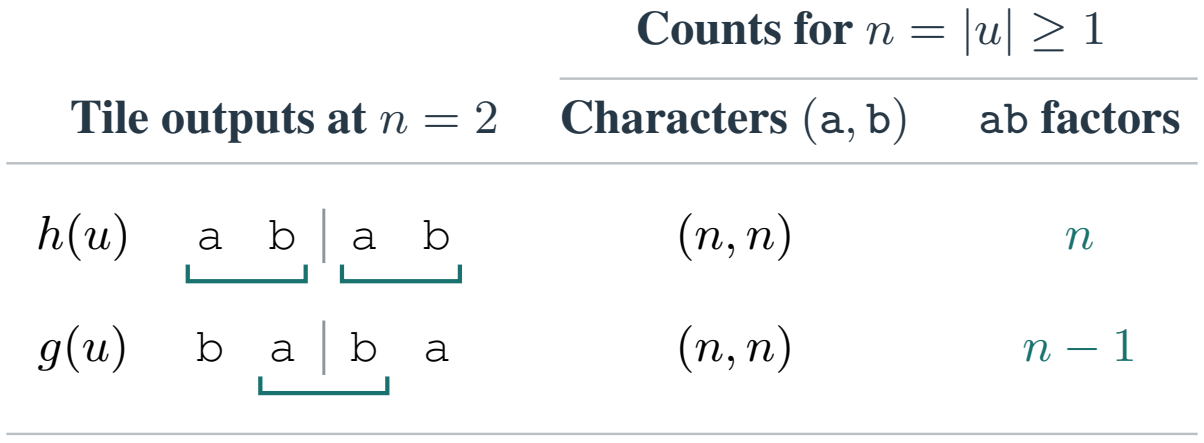
\begin{figure}[t]
\centering
\begin{tikzpicture}[
    x=1cm,
    y=1cm,
    font=\footnotesize,
    heading/.style={anchor=base, inner sep=0pt, font=\footnotesize\bfseries,
                    text=EvidenceInk},
    value/.style={anchor=base, inner sep=0pt},
    letter/.style={value, font=\small\ttfamily},
    rule/.style={draw=EvidenceInk!32, line width=0.45pt},
    boundary/.style={draw=EvidenceInk!53, line width=0.55pt},
    match/.style={draw=EvidenceTeal!78!EvidenceInk, line width=0.80pt}
]

\node[heading] at (5.72,0.59) {Counts for \(n=\len u\geq1\)};
\draw[rule] (3.66,0.36) -- (7.88,0.36);
\node[heading] at (1.84,0) {Tile outputs at \(n=2\)};
\node[heading] at (4.82,0) {Characters \((\mathtt{a},\mathtt{b})\)};
\node[heading] at (7.10,0) {\(\mathtt{ab}\) factors};
\draw[rule] (0,-0.20) -- (7.88,-0.20);

\node[value] at (0.51,-0.77) {\(h(u)\)};
\node[letter] at (1.35,-0.77) {a};
\node[letter] at (1.83,-0.77) {b};
\node[letter] at (2.37,-0.77) {a};
\node[letter] at (2.85,-0.77) {b};
\draw[boundary] (2.10,-0.50) -- (2.10,-0.86);
\draw[match] (1.20,-0.87) -- (1.20,-0.98) -- (1.98,-0.98) -- (1.98,-0.87);
\draw[match] (2.22,-0.87) -- (2.22,-0.98) -- (3.00,-0.98) -- (3.00,-0.87);
\node[value] at (4.82,-0.77) {\((n,n)\)};
\node[value,text=EvidenceTeal!78!EvidenceInk] at (7.10,-0.77) {\(n\)};

\node[value] at (0.51,-1.51) {\(g(u)\)};
\node[letter] at (1.35,-1.51) {b};
\node[letter] at (1.83,-1.51) {a};
\node[letter] at (2.37,-1.51) {b};
\node[letter] at (2.85,-1.51) {a};
\draw[boundary] (2.10,-1.24) -- (2.10,-1.60);
\draw[match] (1.68,-1.61) -- (1.68,-1.72) -- (2.52,-1.72) -- (2.52,-1.61);
\node[value] at (4.82,-1.51) {\((n,n)\)};
\node[value,text=EvidenceTeal!78!EvidenceInk] at (7.10,-1.51) {\(n-1\)};
\draw[rule] (0,-1.99) -- (7.88,-1.99);

\end{tikzpicture}
\caption{Equal Parikh counts with unequal \(\mathtt{ab}\) counts. For every selector \(i\), \(h(i)=\mathtt{ab}\) and \(g(i)=\mathtt{ba}\). Bars separate tiles and brackets mark \(\mathtt{ab}\) occurrences.}
\label{fig:pcp-factor-flow}
\end{figure}

\paragraph{Refutation through necessary abstractions.}
Our primary refutation analysis targets \emph{PCP-shaped constraint structures} built from two directed replacement paths starting at a shared unknown word \(u\in A^+\) over single-character selectors \(A=\{1,\ldots,m\}\).  Each path applies \(R(\cdot,i,t_i)\) once per selector \(i\in A\) with literal tiles \(t_i\in C^\ast\) that contain no symbol of \(A\), and the formula asserts equal outputs.  Under these premises (forming guard \(B_{\mathsf{pcp}}\)), the two paths define morphisms \(h,g:A^\ast\to C^\ast\) constrained by \(h(u)=g(u)\).  Intuitively, equal output strings must share identical character totals, whereas counting short contiguous factors additionally preserves bounded local order (Figure~\ref{fig:pcp-factor-flow}).

Let \(\Psi(w)\in\mathbb N^{|C|}\) be the Parikh character-count vector of \(w\) \citep{Parikh1966,Stjerna2024Parikh}.  Every solution \(u\in A^+\) induces a nonzero selector-count vector \(\vec n\in\mathbb N^{|A|}\setminus\{\vec0\}\) satisfying the order-one abstraction \(\Theta_1\):
\begin{equation}
\label{eq:parikh-balance}
\sum_{i\in A}n_i\bigl(\Psi(h(i))-\Psi(g(i))\bigr)=\vec0.
\end{equation}
Infeasibility of \(\Theta_1\) (checked algebraically) refutes \(B_{\mathsf{pcp}}\); feasibility may be spurious as \(\Psi\) discards order.

\begin{example}[Parikh balance and order loss]
\label{ex:parikh-example}
Let \(A=\{1,2\}\) and \(C=\{\texttt{a},\texttt{b}\}\) with \(h(1)=\texttt{"a"},g(1)=\texttt{"ba"}\) and \(h(2)=\texttt{"ab"},g(2)=\texttt{"b"}\).  With selector counts \(n_1,n_2\), Equation~\eqref{eq:parikh-balance} requires \(n_1+n_2=n_1\) for \(\texttt{a}\) and \(n_2=n_1+n_2\) for \(\texttt{b}\).  This forces \(n_1=n_2=0\) and contradicts \(u\in A^+\), so \(B_{\mathsf{pcp}}\) is refuted.  If instead \(h(i)=\texttt{"ab"}\) and \(g(i)=\texttt{"ba"}\) for both \(i\in A\), every nonzero vector satisfies Equation~\eqref{eq:parikh-balance} even though \(h(u)\neq g(u)\) for all \(u\in A^+\).
\end{example}

To retain local order up to length \(k\geq2\) when all tiles are nonempty, \tool constructs the QF\_LIA abstraction \(\Theta_k\) \citep{Karhumaki2013Abelian}.  It introduces nonnegative integer occurrence counts \(c_v\) for every selector factor \(v\in\bigcup_{\ell=1}^{k}A^\ell\), binary prefix and suffix indicators \(p_v,s_v\) for \(\len v<k\), and binary exact-word indicators \(e_v\) for \(\len v\leq k-2\) (handling words shorter than \(k\)).  Boundary consistency requires \(\sum_{a\in A}p_a=\sum_{a\in A}s_a=1\) and refinement \(p_v=e_v+\sum_{a\in A}p_{va}\), \(s_v=e_v+\sum_{a\in A}s_{av}\).  For each \(\len v<k\), prefix and suffix flow partition occurrences of \(v\) by boundary position or adjacent selector:
\begin{equation}
\label{eq:factor-flow}
c_v=p_v+\sum_{a\in A}c_{av}
   =s_v+\sum_{a\in A}c_{va}.
\end{equation}
To link selector counts to \(h(u)=g(u)\), \tool precomputes constant coefficients \(\beta^h_{q,v}\) and \(\beta^g_{q,v}\) for each output factor \(q\in C^{1\ldots k}\) and selector factor \(v\).  Here \(\beta^h_{q,v}\) (and analogously \(\beta^g_{q,v}\)) counts occurrences of \(q\) in \(h(v)\) that start in the first tile of \(v\) and end in its last tile.  Because nonempty tiles ensure every occurrence of \(q\) spans at most \(\len q\) tiles, equating output-factor counts adds
\(\sum_{1\leq\len v\leq\len q}(\beta^h_{q,v}-\beta^g_{q,v})c_v=0\) for all \(q\in C^{1\ldots k}\).  Full equations and proofs appear in \extref{Appendix~A}{the extended version}.

\begin{proposition}[Factor-flow hierarchy]
\label{prop:factor-flow}
Every solution of a recognized PCP-shaped constraint with nonempty tiles induces a model of \(\Theta_k\).  Every model of \(\Theta_{k+1}\) projects to a model of \(\Theta_k\); \(\Theta_1\) coincides with nonzero Parikh balance, and the refinement is strict in general.
\end{proposition}

Thus \(S_{B_{\mathsf{pcp}}}\subseteq\mathcal P_{\vec x}(\Theta_k)\), which meets the Necessary relation in Table~\ref{tab:semantic-contract}.  \tool submits \(\Theta_k\) to the QF\_LIA component solver: an \unsat verdict learns \(\neg B_{\mathsf{pcp}}\), while \sat or \unknown leaves \(F\) unchanged.  In general, selector variables (\(\sum_{\ell=1}^{k}\len{A}^\ell\) counts plus boundaries) and output equalities (\(\sum_{\ell=1}^{k}\len{C}^\ell\)) grow exponentially in \(k\); for \(\len{A}=3,\len{C}\leq 2,k=4\), \(\Theta_4\) has 210 integer variables and at most 30 output equalities.

\section{Evaluation}
\label{sec:evaluation}

We implement \tool in C++ as an extension to Z3-Noodler for quantifier-free goals.  In our evaluation, the PCP recognizer is instantiated for three single-character selectors and output alphabets of one or two symbols, with factor order \(k=4\); each auxiliary component-solver call receives a 2-second budget.  We address three research questions:
\begin{itemize}
\item \textbf{RQ1:} How effectively and efficiently does joint semantic reasoning solve string constraints with transformations?
\item \textbf{RQ2:} Which constraint structures benefit from joint semantic reasoning, and what validates these gains?
\item \textbf{RQ3:} How do individual analyses, candidate ordering, and abstraction order contribute to solving performance?
\end{itemize}

\subsection{Benchmarks and Experimental Setup}

\paragraph{SMT-COMP benchmarks.}
We select every complete formula containing \code{str.replace\_all} from the SMT-LIB~2025 non-incremental QF\_S and QF\_SLIA release \citep{SMTLIB2025Benchmarks}, giving \EvalSmtlibTotal{} instances across four families.  PCP equates two replacement paths over a shared selector word, RNA models nucleotide-translation chains, Transducer+ checks algebraic properties of composed string functions, and WebApp models sanitization pipelines.  On WebApp, syntactic selection for \code{str.replace\_all} retains 255 of the 340 instances in the CAV~2026 artifact \citep{Chocholaty2026Stabilization}; the excluded 85 use only regex replacement and are all solved by Z3-Noodler.  Applied before any solver run, this selection represents \EvalSmtlibTransformationShare{} of the release yet contains \EvalSmtcompHard{} of the \EvalSmtcompAllHard{} formulas (\EvalSmtcompHardShare{}) left unresolved by all four default baselines.

\paragraph{Split-constraint benchmarks.}
To cover application-oriented string splitting, we include \EvalSplitTotal{} fixed-index, quantifier-free split-constraint formulas from \citet{Han2026SplitSMT}.  Their structural-relaxation encoding normalizes delimiter occurrences to a fresh single-character marker via global replacement (\code{str.replace\_all} or \code{str.replace\_re\_all}), counts markers by deletion, and relates accessed fields and remainders via guarded concatenations.  The retained subset comprises 142 formulas extracted from Java program paths via symbolic execution and 366 synthetic formulas (basic, compound, and application scenarios); variable-index and quantified formulas are excluded prior to running any solver.  Table~\ref{tab:benchmark-structure} summarizes mean operator profiles across all five families, where Pred./RE combines containment, prefix, suffix, regular-expression membership, and digit predicates.

\providecommand{\BenchmarkStructureMeanRows}{%
  PCP & 1,000 & 6.0 & 0.0 & 1.0 & 0.0 \\
  RNA & 1,000 & 4.0 & 0.0 & 1.0 & 0.0 \\
  Transducer+ & 91 & 65.4 & 0.5 & 35.3 & 2.0 \\
  WebApp & 255 & 1.4 & 15.1 & 2.7 & 2.0 \\
  Split & 508 & 4.4 & 5.7 & 5.8 & 5.5 \\
}

\providecommand{\BenchmarkStructureDistributionRows}{%
  PCP & 1,000 & 6/6 & 0/0 & 1/1 & 0/0 \\
  RNA & 1,000 & 4/4 & 0/0 & 1/1 & 0/0 \\
  Transducer+ & 91 & 32/170 & 1/1 & 20/104 & 2/2 \\
  WebApp & 255 & 1/3 & 18/22 & 3/3.6 & 2/2 \\
  Split & 508 & 3/10.3 & 4/16 & 3/14 & 3/13 \\
}

\begin{table}[t]
\centering
\footnotesize
\setlength{\tabcolsep}{2.3pt}
\renewcommand{\arraystretch}{1.00}
\begin{tabular*}{\columnwidth}{@{\extracolsep{\fill}}cccccc@{}}
\toprule
\textbf{Family} & \(\boldsymbol{N}\) & \textbf{Repl.} &
\textbf{Concat.} & \textbf{Pred./RE} & \textbf{Len.} \\
\midrule
\BenchmarkStructureMeanRows
\bottomrule
\end{tabular*}
\caption{Mean source-level operator occurrences per formula.}
\label{tab:benchmark-structure}
\end{table}

\paragraph{Environment and baselines.}
Each solver--formula pair runs with a \EvalTimeout-second wall-clock limit on an Ubuntu 24.04.3 server (AMD EPYC 7702, 256 hardware threads, \(\approx\)2~TB RAM, at most 200 concurrent processes).  We compare \tool against Z3 (v\ExpZThreeVersion{}), cvc5 (v\ExpCvcFiveVersion{}, with \code{-{}-strings-exp}) \citep{DeMoura2008Z3,Barbosa2022Cvc5}, OSTRICH (v\ExpOstrichVersion{}, default \code{-portfolio=none}), and Z3-Noodler (v\ExpNoodlerVersion{}).  Only OSTRICH was pinned to one logical CPU (\code{-threads=1}) to prevent multithreaded execution; the runner imposed no external memory cap.  In a monitored full rerun, available memory stayed above 776~GiB with zero swap activity.  Because raw Split inputs trigger 14 syntax-compatibility parse rejections in cvc5 and 12 in OSTRICH (plus 12 undeclared \code{Float32}/\code{Float64} or symbol errors), we evaluate normalized copies of those syntax-incompatible inputs to separate unsupported syntax from solver failures, and also evaluate OSTRICH's \code{-portfolio=strings} configuration.  Full configurations, error breakdowns, and per-family tables appear in \extref{Appendix~B}{the extended version}.

\providecommand{\OverallResultRows}{%
  Z3 & 134 & 458.54 & 234 & 24.78 & 368 (12.9\%) \\
  cvc5 & 308 & 93.39 & 285 & 1.43 & 593 (20.8\%) \\
  OSTRICH & 726 & 27.06 & 820 & 12.12 & 1,546 (54.2\%) \\
  Z3-Noodler & 845 & 2.81 & 1,300 & 1.08 & 2,145 (75.2\%) \\
  \textbf{TranSMT} & \textbf{888} & \textbf{0.56} & \textbf{1,567} & \textbf{0.78} & \textbf{2,455 (86.0\%)} \\
}

\providecommand{\FamilyGainRows}{%
  PCP & 1,000 & 500 & 754 & +0/+254 \\
  Transducer+ & 91 & 43 & 91 & +43/+5 \\
  Split & 508 & 347 & 355 & +0/+8 \\
}

\providecommand{\DetailedFamilyGainRows}{%
  PCP/\code{3-3-random} & 500 & 500 & 500 & +0/+0 \\
  PCP/\code{3-4-hard} & 500 & 0 & 254 & +0/+254 \\
  RNA & 1,000 & 1,000 & 1,000 & +0/+0 \\
  Transducer+ & 91 & 43 & 91 & +43/+5 \\
  WebApp & 255 & 255 & 255 & +0/+0 \\
  Split & 508 & 347 & 355 & +0/+8 \\
}

\providecommand{\AblationRows}{%
  \code{no-parikh} & 888 & 1,567 & 0 & \textbf{+0.104} \\
  \code{no-factor} & 888 & 1,327 & \(\mathbf{-240}\) & \(-0.061\) \\
  \code{no-witness} & 846 & 1,567 & \(\mathbf{-42}\) & \textbf{+1.385} \\
  \code{no-path} & 888 & 1,562 & \(\mathbf{-5}\) & \textbf{+0.130} \\
  \code{no-local} & 888 & 1,559 & \(\mathbf{-8}\) & \textbf{+0.137} \\
  \midrule
  \code{no-factor/parikh} & 888 & 1,313 & \(\mathbf{-254}\) & \(-0.022\) \\
}

\providecommand{\AblationDetailRows}{%
  \code{full} & 888 & 1,567 & 2,455 \\
  \code{no-parikh} & 888 & 1,567 & 2,455 \\
  \code{no-factor} & 888 & 1,327 & 2,215 \\
  \code{no-witness} & 846 & 1,567 & 2,413 \\
  \code{no-path} & 888 & 1,562 & 2,450 \\
  \code{no-local} & 888 & 1,559 & 2,447 \\
  \code{no-factor/parikh} & 888 & 1,313 & 2,201 \\
}

\providecommand{\CommonTimingRows}{%
  Z3 & 356 & 0.464 & 188.601 \\
  cvc5 & 531 & 1.992 & 52.575 \\
  OSTRICH & 1,455 & 0.356 & 19.422 \\
  Z3-Noodler & 2,145 & 0.775 & 1.761 \\
}

\providecommand{\AblationCommonTimingRows}{%
  \code{no-factor/parikh} & 2,201 & \(-0.022\) \\
  \code{no-parikh} & 2,455 & \textbf{+0.104} \\
  \code{no-factor} & 2,215 & \(-0.061\) \\
  \code{no-witness} & 2,413 & \textbf{+1.385} \\
  \code{no-path} & 2,450 & \textbf{+0.130} \\
  \code{no-local} & 2,447 & \textbf{+0.137} \\
}

\subsection{RQ1: Overall Effectiveness and Efficiency}

\begin{table}[t]
\centering
\footnotesize
\setlength{\tabcolsep}{2.5pt}
\renewcommand{\arraystretch}{1.04}
\begin{tabular*}{\columnwidth}{@{\extracolsep{\fill}}lrrrrr@{}}
\toprule
\multirow{2}{*}{\textbf{Solver}} & \multicolumn{2}{c}{\textbf{SAT}} & \multicolumn{2}{c}{\textbf{UNSAT}} & \multicolumn{1}{c}{\multirow{2}{*}{\textbf{Solved}}} \\
\cmidrule(lr){2-3}\cmidrule(lr){4-5}
 & \textbf{No.} & \textbf{Time (s)} & \textbf{No.} & \textbf{Time (s)} & \\
\midrule
Z3 & 134 & 458.54 & 234 & 24.78 & 368 (12.9\%) \\
cvc5 & 314 & 91.63 & 289 & 1.42 & 603 (21.1\%) \\
OSTRICH & 729 & 28.34 & 822 & 12.22 & 1,551 (54.3\%) \\
Z3-Noodler & 845 & 2.81 & 1,300 & 1.08 & 2,145 (75.2\%) \\
\textbf{TranSMT} & \textbf{888} & \textbf{0.56} & \textbf{1,567} & \textbf{0.78} & \textbf{2,455 (86.0\%)} \\
\bottomrule
\end{tabular*}
\caption{Solved counts and mean runtimes over each solver's \sat/\unsat instances. Solved sets differ across solvers. The cvc5 and OSTRICH rows include compatibility-normalized Split inputs (raw solved totals: 593 and 1,546).}
\label{tab:main-results}
\end{table}

In Table~\ref{tab:main-results}, \tool solves \FinalToolDecided{} formulas (\FinalToolRate{}) vs.\ \FinalBaseDecided{} (\FinalBaseRate{}) for Z3-Noodler, retaining every host-solved instance with the same verdict and adding \FinalDecisionGain{} decisions (\EvalNewSat{} \sat, \EvalNewUnsat{} \unsat). The four default baselines miss \EvalUnique{} instances solved by \tool before and after input normalization, including \EvalSmtcompHardSolved{} of the \EvalSmtcompHard{} hard SMT-COMP cases (\EvalSmtcompHardSolvedRate{}). OSTRICH with \code{-portfolio=strings} solves 2,104 instances (765 \sat, 1,339 \unsat, 12 errors). Adding it to the four default baselines leaves 274 verdicts unique to \tool (14 \sat, 260 \unsat).

On the \FinalHostCommon{} formulas solved by both systems, \tool has a lower mean runtime (\FinalToolHostCommonMean{}~s vs.\ \FinalHostCommonMean{}~s for Z3-Noodler). Pre-search overhead slightly raises the median (0.132~s vs.\ 0.115~s). Of the 399 unresolved formulas, 246 PCP and 113 Split return \unknown, 38 Split time out, and 2 hit \code{std::bad\_alloc}. After input normalization, the four default baselines solve 124 of these (42 \sat, 82 \unsat, all in Split). Adding \tool to their union raises coverage from 2,303 to 2,579, leaving 275 unsolved.

\begin{figure}[t]
\centering
\includegraphics[width=\columnwidth]{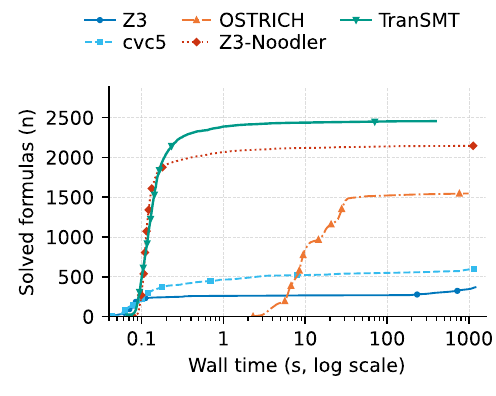}
\caption{Cumulative solved coverage by per-formula time on raw-input main runs (cvc5 and OSTRICH reach 593 and 1,546 solved instances).}
\label{fig:evaluation-coverage}
\end{figure}

In Figure~\ref{fig:evaluation-coverage}, \tool solves \EvalAtOneTool{} formulas within 1~s and \EvalAtSixtyTool{} within 60~s (vs.\ \EvalAtOneBase{} and \EvalAtSixtyBase{} for Z3-Noodler).

\subsection{RQ2: Benefiting Structures and Validation}

\begin{table}[t]
\centering
\footnotesize
\setlength{\tabcolsep}{2.5pt}
\renewcommand{\arraystretch}{1.02}
\begin{tabular*}{\columnwidth}{@{\extracolsep{\fill}}ccccc@{}}
\toprule
\textbf{Family} & \(\boldsymbol{N}\) & \textbf{Z3-Noodler} &
\textbf{TranSMT} & \textbf{Added S/U} \\
\midrule
\FamilyGainRows
\bottomrule
\end{tabular*}
\caption{Solved counts and gains over Z3-Noodler for families with added coverage (RNA: 1,000/1,000; WebApp: 255/255 for both); S/U denotes \sat/\unsat.}
\label{tab:family-gains}
\end{table}

Table~\ref{tab:family-gains} decomposes gains by family (both solvers decide every RNA and WebApp instance).  On \code{pcp-3-4-hard}, coverage rises from 0/500 to 254/500 \unsat.  On Transducer+, coverage rises from 43/91 to 91/91 across all four property classes: 14 commutativity (11 \sat, 3 \unsat), 19 duality (\sat), 11 equivalence (\sat), and 4 idempotence (2 \sat, 2 \unsat).  Split adds 8 \unsat verdicts on constructed instances.  For example, on HTML-unescaping idempotence (Example~\ref{ex:unescape-witness}), bounded witness search finds \code{\&amp;amp;} in under one second, whereas Z3-Noodler and \code{no-witness} time out.

\paragraph{Soundness and verdict validation.}
Every one of the \EvalValidationUnique{} verdicts missed by all four default baselines (\EvalValidationSat{} \sat, \EvalValidationUnsat{} \unsat) reproduced on rerun, and the host model validator accepted all \EvalValidationSat{} \sat models.  Of the \EvalValidationUnsat{} unique \unsat results, 254 are hard PCP instances: we independently reconstructed their order-four QF\_LIA constraints from the source tiles (matching all 254 exported encodings exactly) and confirmed \unsat on every exported goal with both Z3 and cvc5.  On \FinalKnownSatInstances{} satisfiable PCP instances with known solutions, factor flow returned \unknown on all \FinalKnownSatToolUnknown{} cases with zero false \unsat verdicts; structural checks found \FinalFlowValidationViolations{} flow violations across \FinalFlowValidationWords{} selector words and \FinalOutputValidationViolations{} output-factor violations across \FinalOutputValidationInstances{} solutions (see \extref{Appendix~B}{the extended version}).

\subsection{RQ3: Component Contributions and Sensitivity}

\begin{table}[t]
\centering
\footnotesize
\setlength{\tabcolsep}{2.2pt}
\renewcommand{\arraystretch}{1.02}
\begin{tabular*}{\columnwidth}{@{\extracolsep{\fill}}ccccc@{}}
\toprule
\multirow{2}{*}{\textbf{Disabled}} & \multicolumn{3}{c}{\textbf{Solved}} & \multirow{2}{*}{\textbf{Time \(\boldsymbol{\Delta}\) (s)}} \\
\cmidrule(lr){2-4}
 & \textbf{SAT} & \textbf{UNSAT} & \(\boldsymbol{\Delta}\) & \\
\midrule
\AblationRows
\bottomrule
\end{tabular*}
\caption{Component ablations.  Time \(\Delta\) is the mean Disabled-minus-Full runtime over instances solved by both configurations in each row (positive indicates slowdown).  \code{no-factor/parikh} disables both PCP abstractions.}
\label{tab:component-ablation}
\end{table}

All variants in Table~\ref{tab:component-ablation} retain exact fixed-point and duplicate rewrites and agree on common verdicts. The \code{no-local} variant disables guarded local lemmas. Disabling factor flow loses 240 \unsat verdicts, disabling bounded witnesses loses 42 \sat verdicts and causes the largest common-set slowdown (+1.385~s), and disabling path or local reasoning loses 5 or 8 \unsat verdicts (+0.130~s and +0.137~s), respectively. Disabling Parikh alone preserves coverage while adding 0.104~s on the common set, and with factor flow disabled, Parikh contributes 14 \unsat verdicts.

\paragraph{Sensitivity to ordering and factor order.}
On all \EvalTotal{} formulas, interaction-priority witness ordering solves 888 \sat instances, compared with 879 under traversal order and 879--886 across five random seeds.  On the 1,000 SMT-LIB PCP formulas, factor orders \(k=1\ldots 5\) yield monotonically increasing \unsat coverage (514, 625, 713, 754, 786), matching Proposition~\ref{prop:factor-flow}; raising \(k=4\) to \(5\) adds 32 \unsat verdicts at a 25.0\% mean runtime cost on the 754 common instances (0.346~s to 0.432~s).

\section{Related Work}
\label{sec:related-work}

\paragraph{Solving string transformations.}
Complete procedures for selected fragments rely on transducer preimages, restricted dependencies, automata propagation, stabilization, and direct transducer reasoning \citep{Yu2010Stranger,Lin2016Transducers,Chen2018ReplaceAll,Holik2018Sloth,Abdulla2019ChainFree,Chen2019Ostrich,Hague2025Ostrich2,Chen2024Noodler,Chocholaty2025Noodler,Chocholaty2026Stabilization,Hague2025RCP}.  Early symbolic-execution work models fixed-length C string-handling functions as logical sub-constraints for path solving \citep{Ruan2008StrGen}, while constraint-programming and local-search solvers target finite or bounded domains \citep{Amadini2018Sweep,Winter2020EditDistance,Han2026AllDiff} and structural relaxation reduces string splitting to replacement and length primitives \citep{Han2026SplitSMT}.  \tool addresses formulas outside single decidable fragments by retaining transformation atoms and joining their atom-, path-, and formula-level consequences for the host solver.

\paragraph{High-level semantics and abstractions.}
SMT solvers simplify unreduced string terms via context-dependent simplification and high-level abstractions \citep{Berzish2017Z3str3,Reynolds2017Extensions,Reynolds2017Context,Reynolds2019HighLevel,Mora2021Z3str4,Notzli2022Lazier}; \tool extends this idea to relations jointly supported by active transformation atoms and side literals.  Parikh and flattening abstractions underlie Norn, Flatten, and Trau \citep{Parikh1966,Abdulla2014StringVerification,Abdulla2017Flatten,Abdulla2018Trau}, linking string reasoning to linear-arithmetic SMT \citep{Ge2025SharpSMT}; our factor-flow hierarchy refines Parikh counts with ordered \(k\)-factors \citep{Karhumaki2013Abelian}.  Beyond strings, SMT solvers couple preprocessing, optimization, or external guidance with core search across arithmetic and quantified theories \citep{Jia2023BitBlasting,Liu2023NRAgo,Jia2025OMT,Lv2026QuantifiedSMT}.  Finally, our semantic contract specializes lemmas and splitting on demand \citep{DeMoura2002Lemmas,Barrett2006Splitting,Nieuwenhuis2006DPLL}, binding each relation to its support guard, auxiliary projection, and permitted action.

\section{Conclusion}

\tool derives atom- and path-level summaries from active transformations and joins them with formula-level side constraints. Its semantic contract tracks active premises, auxiliary projections, and proof direction so guarded consequences, bounded \sat witnesses, and factor-flow refutations can be used soundly in DPLL(\(T\)).

On \EvalTotal{} formulas, \tool decides every formula solved by Z3-Noodler and \EvalNew{} more. Future work includes generalizing factor-flow recognition and extending joint path analysis to regex replacement.

\bibliography{transmt}

\clearpage
\appendix
\setcounter{secnumdepth}{2}
\raggedbottom
\section{Soundness and Analysis Details}
\label{sec:supplement-method}

We use the notation of the main paper: \(\Phi\) and \(F\) are the original and current formulas, \(L\) and \(B\) are a component support and its guard, and \(L_c\) and \(B_c\) are their candidate-specific counterparts.  In a result-specific obligation, \(B=B_c\), \(S_B=\mathcal M_{\vec x}(F\wedge B)\), and \(R(s,p,r)=\ra(s,p,r)\).

The analyses instantiate the four semantic relations used in the main paper: replacement identities are exact, atom- and path-level summaries are guarded consequences, concrete witnesses are sufficient restrictions, and Parikh and factor-flow constraints are necessary abstractions.  Each result retains the premises used in its derivation.  A \emph{component solver} denotes an auxiliary SMT invocation on an analysis-specific obligation, such as \(K_w\) or \(\Theta_k\); only its relation-appropriate verdict is transferred.

\subsection{Sound Integration}

\ifextended
\begin{proof}[Proof of Theorem~\ref{thm:safe-consumption}]
\else
\begin{theorem}[Sound integration]
Let \(F\) be the current solver goal, initially \(\Phi\), and use the result-specific guard \(B=B_c\).  If every analysis satisfies its declared semantic relation, every component solver returns sound verdicts on its submitted goal, and the solver performs only the corresponding sound actions, then every terminal verdict of a finite run is sound for \(\Phi\).
\end{theorem}
\begin{proof}
\fi
Maintain the invariant \(\mathcal M_{\vec x}(F)=\mathcal M_{\vec x}(\Phi)\).  An exact rewrite preserves it by definition.  A guarded consequence candidate \(Q\) adds \(B\Rightarrow Q\), which follows from \(F\wedge B\Rightarrow Q\).  If a necessary abstraction \(\Theta\) receives a sound \unsat result, then \(S_B\subseteq\mathcal P_{\vec x}(\Theta)=\emptyset\).  Thus \(F\wedge B\Rightarrow\false\), and the learned \(\neg B\) also follows from \(F\).  These additions preserve the invariant.  If a sufficient restriction \(K\) receives a sound \sat result, its model projects into \(S_B\), hence into a model of \(F\) and \(\Phi\).  Discarded and inconclusive results leave \(F\) unchanged.  Any remaining terminal verdict comes from the sound solver on the current \(F\), and the invariant transfers it to \(\Phi\).
\end{proof}

\subsection{Analysis Details}

\paragraph{Replacement fixed-point identity.}
Fix a valuation of \(s,p,r\).  The reverse implication of \(s=R(s,p,r)\Longleftrightarrow p=\epsilon\vee\neg\contains(s,p)\vee p=r\) follows directly from replacement semantics.  For the forward direction, assume \(p\neq\epsilon\) and that replacement selects \(n\geq1\) occurrences.  Equality of the source and result lengths gives \(n(\len r-\len p)=0\), hence \(\len r=\len p\).  Write the source at its first selected occurrence as \(\alpha p\beta\).  The result has prefix \(\alpha r\).  Equality of the complete words, cancellation of \(\alpha\), and equal lengths of \(p,r\) force \(p=r\).

\paragraph{Path equality.}
Let \(\Gamma\) contain the literal pattern characters on two single-character replacement paths, and let \(H_1,H_2\) be their composite homomorphisms.  Characters outside \(\Gamma\) are fixed by both maps, so \(\bigwedge_{\gamma\in\Gamma}H_1(\gamma)=H_2(\gamma)\) gives equality on every generator of \(\Sigma^\ast\).  Both maps preserve \(\epsilon\) and concatenation.  Induction on word length therefore gives \(H_1(s)=H_2(s)\) for every \(s\in\Sigma^\ast\).

\paragraph{Sufficient witness restrictions.}
The witness analysis uses the separator-count and literal-transformation structures defined in the main paper.  For the former, it constructs short source words from exposed separators, inferred counts, length bounds, and \(\contains\) substrings.  For the latter, it extracts literal replacement rules from active \code{str.replace\_all} terms, ranks edges whose patterns or replacements match or contain those of other edges (breaking ties toward length-changing rules), generates candidate words from constant patterns, replacements, and one-step inverse images, deduplicates them, filters to \(\len w\leq32\), and retains at most 16 distinct bindings \(x=w\).

For each binding, the DPLL(\(T\)) component solver checks a strengthening \(K_w\) of the current assertions and assumptions together with \(x=w\).  The construction ensures
\(K_w\Rightarrow F\wedge B_c\wedge(x=w)\), so a \sat model witnesses the original goal.  Any other outcome rejects only that candidate.

\paragraph{PCP necessary abstractions.}
The supported PCP fragment has a nonempty word over three selectors and two replacement chains that enumerate the same selectors without reintroducing them.  The chain, source-membership, alias, and output-equality premises form \(B_{\mathsf{pcp}}\).  This instantiates the general morphism construction with three selectors and an output alphabet of at most two symbols.  Parikh balance uses a nonzero tile-count vector; factor flow additionally requires nonempty tile words.  Both are necessary abstractions of the supported PCP equation.

\begin{lemma}[Recognized chain semantics]
\label{lem:supp-recognized-chain}
Let \(A\) be a finite selector alphabet.  A chain that applies \(R(\cdot,a,h(a))\) once for each \(a\in A\) maps every \(u\in A^\ast\) to \(h(u)\), provided no \(h(a)\) contains a symbol of \(A\).
\end{lemma}
\begin{proof}
Each step replaces every remaining occurrence of one selector.  An inserted tile contains no selector, so no later step changes it or creates a new occurrence.  After all steps, each original letter \(a\) has independently become \(h(a)\), with concatenation preserved.  The recognizer checks these premises for both chains, so their asserted output equality is \(h(u)=g(u)\).
\end{proof}

\subsection{Factor-Flow Constraints}

Let \(A\) be a finite selector alphabet, let \(u\in A^+\) be the unknown selector word, and fix order \(k\).  Let \(C\) be the finite union of characters in the tile images.  The construction is defined for arbitrary finite \(\lvert A\rvert\) and \(\lvert C\rvert\); the evaluated fragment has \(\lvert A\rvert=3\) and \(1\leq\lvert C\rvert\leq2\).  For every \(v\in A^\ell\), \(1\leq\ell\leq k\), the integer \(c_v\geq0\) denotes the number of occurrences of \(v\) in \(u\).  For \(\ell<k\), binary variables \(p_v,s_v\) indicate that \(v\) is, respectively, the length-\(\ell\) prefix and suffix of \(u\).  For \(\ell\leq k-2\), binary \(e_v\) indicates \(u=v\).  At order \(k=1\), no boundary variable is needed, and nonemptiness is imposed directly as \(\sum_{a\in A}c_a\geq1\).  For \(k\geq2\), the boundary variables obey
\begingroup
\allowdisplaybreaks[4]
\begin{align}
\sum_{a\in A}p_a&=\sum_{a\in A}s_a=1, \label{eq:supp-boundary-one}\\
\sum_{v\in A^{\ell+1}}p_v&\leq\sum_{v\in A^\ell}p_v, \label{eq:supp-boundary-sums}\\
\sum_{v\in A^{\ell+1}}s_v&=\sum_{v\in A^{\ell+1}}p_v, \label{eq:supp-boundary-match}\\
\sum_{v\in A^\ell}e_v+\sum_{v\in A^{\ell+1}}p_v
&=\sum_{v\in A^\ell}p_v, \label{eq:supp-exact-sum}\\
p_v&=e_v+\sum_{a\in A}p_{va},
\label{eq:supp-prefix-refine}\\
s_v&=e_v+\sum_{a\in A}s_{av}.
\label{eq:supp-suffix-refine}
\end{align}
\endgroup
where Equations~\eqref{eq:supp-boundary-sums} through \eqref{eq:supp-suffix-refine} range over \(1\leq\ell\leq k-2\).  Occurrence flow is imposed for \(1\leq\ell<k\):
\begin{equation}
\label{eq:supp-occurrence-flow}
c_v=p_v+\sum_{a\in A}c_{av}
   =s_v+\sum_{a\in A}c_{va}.
\end{equation}
For an actual word, these equations simply partition occurrences according to whether they touch a boundary or can be extended by one selector.  The exact-length variables account for words that end before length \(k\).

\begin{lemma}[Canonical selector assignment]
\label{lem:supp-canonical-factor-counts}
For every \(u\in A^+\), set \(c_v=\occ{u}{v}\), \(p_v=[v\preceq_{\rm pre}u]\), \(s_v=[v\preceq_{\rm suf}u]\), and \(e_v=[u=v]\).  These values satisfy Equations~\eqref{eq:supp-boundary-one} through \eqref{eq:supp-occurrence-flow}.
\end{lemma}
\begin{proof}
At every available length there is one prefix and one suffix.  A prefix or suffix either is the complete word, recorded by \(e_v\), or extends uniquely by one selector.  Likewise, every occurrence of \(v\) either touches the corresponding boundary or has one preceding or following selector.  These partitions give the stated equations.
\end{proof}

It remains to connect selector factors to the two PCP outputs.  Let \(h,g:A^\ast\rightarrow C^\ast\) be the two tile morphisms.  For an output factor \(q\in C^{1\ldots k}\), define \(\beta^h_{q,v}\) as the number of occurrences of \(q\) in \(h(v)\) that start in the first tile of \(v\) and end in its last tile.  Define \(\beta^g_{q,v}\) analogously.  These coefficients are constants computed from the tile images.  Factor flow adds
\begin{equation}
\label{eq:supp-output-balance}
\sum_{\substack{v\in A^+\\1\leq \len v\leq \len q}}
  \bigl(\beta^h_{q,v}-\beta^g_{q,v}\bigr)c_v=0
\quad\text{for all }q\in C^{1\ldots k}.
\end{equation}
Every occurrence of \(q\) has a unique minimal selector span \(v\).  Nonempty tiles imply \(\len v\leq\len q\), so Equation~\eqref{eq:supp-output-balance} counts each occurrence exactly once.  Consequently, \(h(u)=g(u)\) entails all of these constraints.  This is the factor-flow obligation used by the necessity proposition in the main paper.

Let \(\Theta_k\) denote the conjunction of the nonemptiness, boundary, occurrence-flow, and output-factor constraints through order \(k\).  This notation is the same as in the main paper.

\begin{proposition}[Factor-order refinement]
\label{prop:supp-factor-order-refinement}
For fixed recognized nonempty tiles and every \(k\geq1\), each order-\((k+1)\) satisfying assignment projects to an order-\(k\) assignment.  Hence a refutation at order \(k\) remains a refutation at every larger order.  On the nonempty-tile recognition domain of factor flow, order \(1\) is the nonzero Parikh-balance condition.
\end{proposition}
\begin{proof}
For \(k\geq2\), discard the variables for the longest factors and boundaries; all lower-order equations remain.  At \(k=1\), the order-2 prefix and flow equations imply \(\sum_{a\in A}c_a\geq1\), while the length-one output equations equate the character totals of \(h(u)\) and \(g(u)\).
\end{proof}

The refinement is strict.  Let
\[
\begin{array}{c|ccc}
i&1&2&3\\ \hline
h(i)&a&a&b\\
g(i)&b&b&a
\end{array}
\]
over \(C=\{a,b\}\).  The nonzero counts \((c_1,c_2,c_3)=(1,1,2)\) satisfy order 1.  For order 2, group \(A_0=\{1,2\}\) and \(A_1=\{3\}\).  Write \(N_i\) for the length-one count of group \(A_i\), \(E_{ij}\) for grouped bigram counts, and \(P_i\) for grouped prefix indicators.  Length-one balance gives \(N_0=N_1\), while output factors \(aa\) and \(ab\) give \(E_{00}=E_{11}\) and \(E_{01}=E_{10}\).  Summed incoming flow gives
\[
N_0=P_0+E_{00}+E_{10},\qquad
N_1=P_1+E_{01}+E_{11}.
\]
Thus \(P_0=P_1\), contradicting the binary boundary equation \(P_0+P_1=1\).  Order 2 is therefore infeasible although Parikh balance holds.

For the experimental setting \(|A|=3\) and \(k=4\), the abstraction has 120 occurrence variables, 39 prefix and 39 suffix variables, and 12 exact-length variables: 210 integer variables in total.  With a binary output alphabet it generates at most \(2+4+8+16=30\) output-factor equalities, in addition to the flow constraints.  In general, both the selector-variable count \(\sum_{\ell=1}^{k}|A|^\ell\) and the number of output equalities \(\sum_{\ell=1}^{k}|C|^\ell\) are exponential in \(k\).

\section{Experimental Details}
\label{sec:supp-evaluation}

\subsection{Benchmark Construction and Structure}

\paragraph{Split benchmark encoding.}
We evaluate the fixed-index, quantifier-free subset of the split-constraint benchmarks introduced by \citet{Han2026SplitSMT}.  For a split source \(x\) and a literal delimiter \(\delta\), their structural-relaxation encoding chooses a fresh one-character marker \(\kappa\), constrains \(\kappa\) not to occur in \(x\), and normalizes every delimiter occurrence:
\begin{equation*}
\begin{aligned}
x^\kappa &= R(x,\delta,\kappa),\\
n &= 1+\len{x^\kappa}-\len{R(x^\kappa,\kappa,\epsilon)}.
\end{aligned}
\end{equation*}
The second equation counts the markers in \(x^\kappa\), so \(n\) is the number of split fields.  For regular-expression delimiters, \code{str.replace\_re\_all} maps each selected match to \(\kappa\).  Literal delimiters are nonempty, and regular-expression delimiters exclude empty-string matches.

For every referenced fixed index \(i\), the encoding introduces field variables \(s_0,\ldots,s_i\), a normalized prefix \(y_{\mathsf{pre}}\), a tail \(y_{\mathsf{tail}}\), and Boolean guards \(b_i\).  The central relationships have the form
\begin{equation*}
\begin{aligned}
x^\kappa &= y_{\mathsf{pre}}\cdot y_{\mathsf{tail}},\\
b_i &\Longleftrightarrow
  y_{\mathsf{pre}}=s_0\cdot\kappa\cdots\kappa\cdot s_i,\\
y_{\mathsf{tail}}&=\epsilon
  \ \vee\ \mathsf{prefixof}(\kappa,y_{\mathsf{tail}}).
\end{aligned}
\end{equation*}
Access constraints select guards whose materialized prefix reaches the requested index, and the marker count checks that the index is in range.  For a positive Java split limit, the last selected field represents the unsplit remainder; a guarded equality relates its normalized form to \(s_i\cdot y_{\mathsf{tail}}\).  The retained encodings cover positive limits and the unbounded case; Java limit zero, which removes trailing empty fields, is excluded.

\paragraph{Sources, categories, and WebApp selection.}
The retained Split subset contains 142 formulas extracted from Java program paths via symbolic execution and 366 synthetic examples (194 basic, 88 compound, and 84 application scenarios) from \citet{Han2026SplitSMT}, summarized in Table~\ref{tab:supp-split-composition}; variable-index and quantified formulas are excluded prior to running any solver.  On the SMT-COMP WebApp family, syntactic selection for \code{str.replace\_all} retains 255 of the 340 instances in the CAV~2026 artifact \citep{Chocholaty2026Stabilization} (243 with \code{str.replace\_all} only and 12 with both \code{str.replace\_all} and regex replacement); the excluded 85 contain only regex replacement and are all solved by Z3-Noodler (26 \sat, 59 \unsat).

\begin{table}[H]
\centering
\footnotesize
\setlength{\tabcolsep}{3pt}
\begin{tabular}{@{}llr@{}}
\toprule
Source & Category & Formulas \\
\midrule
Java program paths & Program paths & 142 \\
Constructed & Basic & 194 \\
Constructed & Compound & 88 \\
Constructed & Application scenarios & 84 \\
\midrule
Total & & 508 \\
\bottomrule
\end{tabular}
\caption{Composition of the Split benchmark set.}
\label{tab:supp-split-composition}
\end{table}

The evaluated population retains fixed-index, quantifier-free formulas.  Formulas with variable split indices or split expressions under quantifiers are outside this population.  The category assignment and syntactic selection are applied before running any solver.

Three constructed inputs have a marker-avoidance omission in their released encodings.  The original SplitSMT files 1448732, 1884665, and 649239 appear in this corpus as \code{basic\_0025}, \code{basic\_0054}, and \code{basic\_0091}, respectively.  These files exclude the marker from the source string but omit the corresponding exclusion from extracted fields, so the released formulas permit a field to contain the marker.  TranSMT and Z3-Noodler both return \sat on all three released formulas.  Restoring the field exclusions makes the corresponding intended split constraints \unsat, matching native split semantics.  These inputs remain in the 508-formula released-file population and contribute no additional TranSMT decisions.

\paragraph{Operator profiles.}
The main paper reports mean operator occurrences.  Table~\ref{tab:supp-benchmark-structure} complements those means with the median and 90th percentile, written median/\(P_{90}\); \(P_{90}\) is the value at or below which 90\% of the formulas in a family fall.

\providecommand{\BenchmarkStructureMeanRows}{%
  PCP & 1,000 & 6.0 & 0.0 & 1.0 & 0.0 \\
  RNA & 1,000 & 4.0 & 0.0 & 1.0 & 0.0 \\
  Transducer+ & 91 & 65.4 & 0.5 & 35.3 & 2.0 \\
  WebApp & 255 & 1.4 & 15.1 & 2.7 & 2.0 \\
  Split & 508 & 4.4 & 5.7 & 5.8 & 5.5 \\
}

\providecommand{\BenchmarkStructureDistributionRows}{%
  PCP & 1,000 & 6/6 & 0/0 & 1/1 & 0/0 \\
  RNA & 1,000 & 4/4 & 0/0 & 1/1 & 0/0 \\
  Transducer+ & 91 & 32/170 & 1/1 & 20/104 & 2/2 \\
  WebApp & 255 & 1/3 & 18/22 & 3/3.6 & 2/2 \\
  Split & 508 & 3/10.3 & 4/16 & 3/14 & 3/13 \\
}

\begin{table}[H]
\centering
\footnotesize
\setlength{\tabcolsep}{3pt}
\renewcommand{\arraystretch}{1.08}
\begin{tabular}{@{}lrrrrr@{}}
\toprule
Family & \(N\) & Repl. & Concat. & Pred./RE & Len. \\
\midrule
\BenchmarkStructureDistributionRows
\bottomrule
\end{tabular}
\caption{Distribution of source-level operator occurrences by benchmark family.  Each definition body is counted once.}
\label{tab:supp-benchmark-structure}
\end{table}

Pred./RE combines containment, prefix, suffix, regular-expression membership, and digit predicates.

\subsection{Experimental Setup}

\paragraph{Environment.}
Each solver--formula pair ran independently with a \EvalTimeout-second wall-clock limit on an Ubuntu 24.04.3 server with 256 hardware threads from AMD EPYC 7702 processors and approximately 2~TB of memory.  At most 200 solver processes ran concurrently.  Only OSTRICH was pinned to one logical CPU (with \code{-threads=1}) to prevent multithreaded execution; the runner imposed no external process-wide memory cap (note that OSTRICH's stock launcher sets JVM \code{-Xss20000k -Xmx2000m}).  In a full monitored rerun across all solvers, available system memory remained above 776~GiB on every host with zero swap activity.

\paragraph{Solver configurations.}
cvc5 uses the \code{-{}-strings-exp} option to support extended string functions; the other baselines used their standard configurations.  Table~\ref{tab:supp-configurations} records the versions, revisions, and relevant solver settings.

\begin{table}[H]
\centering
\footnotesize
\setlength{\tabcolsep}{3pt}
\renewcommand{\arraystretch}{1.08}
\begin{tabular}{@{}L{0.20\columnwidth}L{0.73\columnwidth}@{}}
\toprule
System & Version, revision, and relevant settings \\
\midrule
Z3 & 5.0.0, \code{c9a4a5907}; \code{model=true}. \\
cvc5 & 1.3.5.dev, \code{ed5e08073b};
  \code{-{}-lang smt2.6 -{}-strings-exp -{}-produce-models}. \\
OSTRICH & 2.0.1;
  \code{-stringSolver=}\newline\code{ostrich.OstrichStringTheory};
  \code{-portfolio=none -threads=1}. \\
Z3-Noodler & 4.16.0, \code{859a0eddc70954a2};
  \code{model=true smt.string\_solver=noodler}. \\
\tool & \ExpTranSmtVersion{};
  \code{-st model=true smt.string\_solver=noodler smt.str.transmt=true},
  with all five analyses enabled. \\
\bottomrule
\end{tabular}
\caption{Solver versions and relevant command-line settings.}
\label{tab:supp-configurations}
\end{table}

\paragraph{Measures and outcome accounting.}
We report solved \sat and \unsat counts and mean runtime.  Errors, \unknown, and timeouts are counted as unsolved outcomes.  Table~\ref{tab:supp-errors} records the observed solver errors separately.

\begin{table}[H]
\centering
\footnotesize
\setlength{\tabcolsep}{3pt}
\begin{tabular}{@{}L{0.25\columnwidth}L{0.68\columnwidth}@{}}
\toprule
System (errors) & Classification on Split formulas \\
\midrule
cvc5 (14) & Parse rejection: six non-standard \code{RegEx} sorts and
  eight shadowed \code{to\_int}/\code{str.to\_int} definitions. \\
OSTRICH (24) & Twelve non-standard regex-sort or shadowed-symbol errors,
  eleven undeclared \code{Float32}/\code{Float64} sort aliases, and one undeclared symbol. \\
Z3-Noodler (2) & \code{std::bad\_alloc} on two formulas. \\
\tool (2) & The same two \code{std::bad\_alloc} cases. \\
\bottomrule
\end{tabular}
\caption{Solver errors and their classifications.}
\label{tab:supp-errors}
\end{table}

On compatibility-normalized copies of its 14 error inputs, cvc5 reports 6 \sat, 4 \unsat, and 4 timeouts (raising its total from 593 to 603: 314 \sat at 91.63~s mean, 289 \unsat at 1.42~s mean).  OSTRICH (\code{-portfolio=none}) reports 3 \sat, 2 \unsat, and 7 timeouts on its 12 normalized syntax-error inputs (raising its total from 1,546 to 1,551: 729 \sat at 28.34~s mean, 822 \unsat at 12.22~s mean); its other 12 errors involve undeclared \code{Float32}/\code{Float64} sorts or an undeclared symbol outside this normalization.

We also evaluated the \code{-portfolio=strings} configuration of OSTRICH on the normalized corpus in a separate coverage run (765 \sat, 1,339 \unsat, 738 timeouts, 12 errors; 2,104 solved total: PCP 478, RNA 1,000, Transducer+ 44, WebApp 185, Split 397).  Adding this run to the four default baselines leaves 274 verdicts unique to \tool (14 \sat, 260 \unsat).

\subsection{RQ1: Overall Effectiveness and Efficiency}

\begin{table}[H]
\centering
\scriptsize
\setlength{\tabcolsep}{2.5pt}
\renewcommand{\arraystretch}{1.03}
\begin{tabular}{@{}lrrr@{}}
\toprule
Family & \(N\) & Z3 & cvc5 \\
\midrule
PCP & 1,000 & 0/0/1,000/0/0 & 0/0/0/1,000/0 \\
RNA & 1,000 & 96/5/0/899/0 & 0/0/0/1,000/0 \\
Transducer+ & 91 & 0/1/90/0/0 & 57/1/0/33/0 \\
WebApp & 255 & 3/151/61/40/0 & 78/156/0/21/0 \\
Split & 508 & 35/77/368/28/0 & 173/128/9/184/14 \\
\midrule
Total & 2,854 & 134/234/1,519/967/0 & 308/285/9/2,238/14 \\
\bottomrule
\end{tabular}

\vspace{0.5em}

\begin{tabular}{@{}lrr@{}}
\toprule
Family & \(N\) & OSTRICH \\
\midrule
PCP & 1,000 & 0/0/0/1,000/0 \\
RNA & 1,000 & 500/500/0/0/0 \\
Transducer+ & 91 & 45/1/0/45/0 \\
WebApp & 255 & 28/150/0/77/0 \\
Split & 508 & 153/169/2/160/24 \\
\midrule
Total & 2,854 & 726/820/2/1,282/24 \\
\bottomrule
\end{tabular}

\vspace{0.5em}

\begin{tabular}{@{}lrrr@{}}
\toprule
Family & \(N\) & Z3-Noodler & \tool \\
\midrule
PCP & 1,000 & 0/500/500/0/0 & 0/754/246/0/0 \\
RNA & 1,000 & 500/500/0/0/0 & 500/500/0/0/0 \\
Transducer+ & 91 & 39/4/0/48/0 & 82/9/0/0/0 \\
WebApp & 255 & 97/158/0/0/0 & 97/158/0/0/0 \\
Split & 508 & 209/138/123/36/2 & 209/146/113/38/2 \\
\midrule
Total & 2,854 & 845/1,300/623/84/2 & 888/1,567/359/38/2 \\
\bottomrule
\end{tabular}
\caption{Complete categorical outcomes.  Each cell reports SAT/UNSAT/UNKNOWN/TIMEOUT/ERROR in that order.}
\label{tab:supp-full-outcomes}
\end{table}

\begin{table}[H]
\centering
\footnotesize
\setlength{\tabcolsep}{3pt}
\begin{tabular}{@{}lrrr@{}}
\toprule
Baseline & Common & \tool (s) & Baseline (s) \\
\midrule
\CommonTimingRows
\bottomrule
\end{tabular}
\caption{Mean runtime on raw inputs solved with the same verdict by \tool and the paired baseline.}
\label{tab:supp-common-timing}
\end{table}

All four solver pairs agree on every common verdict.  The corresponding \sat/\unsat decomposition is 134/222 for Z3, 274/257 for cvc5, 698/757 for OSTRICH, and 845/1,300 for Z3-Noodler.  On the 2,145 formulas jointly solved by \tool and Z3-Noodler, median runtimes are 0.132~s versus 0.115~s (means 0.775~s versus 1.761~s).

\paragraph{Virtual best solver and unresolved outcomes.}
Across all \EvalTotal{} formulas, the four default baselines jointly solve 2,297 instances on raw inputs (2,303 after compatibility normalization), rising to 2,573 (2,579 normalized) when \tool is added.  Of the 399 instances unresolved by \tool, 246 PCP and 113 Split instances return \unknown, 38 Split instances time out, and 2 Split instances fail with \code{std::bad\_alloc}.  After input normalization, the default baselines solve 124 of these 399 instances (42 \sat, 82 \unsat, all in Split), leaving 275 formulas unsolved by all five solvers.

\subsection{RQ2: Benefiting Structures and Sources of Gains}

\begin{table}[H]
\centering
\footnotesize
\setlength{\tabcolsep}{3pt}
\begin{tabular}{@{}lrrrr@{}}
\toprule
Family & \(N\) & Z3-Noodler & \tool & Added S/U \\
\midrule
\DetailedFamilyGainRows
\bottomrule
\end{tabular}
\caption{Coverage relative to Z3-Noodler, with PCP divided into its two benchmark subfamilies; S/U denotes \sat/\unsat.}
\label{tab:supp-family-gains}
\end{table}

Within Split, both systems decide 76 of the 142 Java program-path formulas; on the 366 constructed formulas, Z3-Noodler decides 271 and \tool decides 279.  Thus all eight added Split decisions are \unsat{} constructed instances.

\paragraph{Additional decisions.}
Of the \EvalValidationUnique{} decisions missed by all four baselines, \EvalValidationSat{} are \sat and \EvalValidationUnsat{} are \unsat.  Reruns reproduced every verdict, and the Z3-Noodler model validator accepted all \sat models.
Only two are Split instances: \code{basic\_0146}, on which cvc5 and OSTRICH time out and the two Z3 configurations return \unknown, and \code{scenario\_0043}.  The latter's raw input uses \code{(RegEx String)}; after replacing it by \code{RegLan}, both cvc5 and OSTRICH time out.

\begin{table}[H]
\centering
\footnotesize
\setlength{\tabcolsep}{3pt}
\begin{tabular}{@{}lrrL{0.88in}@{}}
\toprule
Result & Additional & Reproduced & Additional check \\
\midrule
SAT & 15 & 15 & Model validation \\
UNSAT & 261 & 261 & Verdict reproduced \\
Total & 276 & 276 & All verdicts reproduced \\
\bottomrule
\end{tabular}
\caption{Reproducibility of the \EvalValidationUnique{} \tool results missed by all four baselines.}
\label{tab:supp-verdict-validation}
\end{table}

\paragraph{Factor-flow validation.}
Table~\ref{tab:supp-soundness-checks} checks the necessary conditions on feasible assignments and compares PCP verdicts with the configuration that disables both PCP abstractions.

\begin{table}[H]
\centering
\footnotesize
\setlength{\tabcolsep}{2pt}
\renewcommand{\arraystretch}{1.08}
\begin{tabular}{@{}L{0.20\columnwidth}L{0.33\columnwidth}L{0.35\columnwidth}@{}}
\toprule
Property & Test population & Result \\
\midrule
Known feasible instances & \FinalKnownSatInstances{} satisfiable PCP instances; factor flow applicable to all & \FinalKnownSatToolUnknown{} \unknown, \FinalKnownSatToolSat{} \sat, and \FinalKnownSatToolUnsat{} \unsat; no false \unsat observed. \\
Selector-flow equations & \FinalFlowValidationWords{} selector words & \FinalFlowValidationViolations{} violations of the canonical flow assignment. \\
Output-factor equations & \FinalOutputValidationInstances{} PCP instances with known solutions & \FinalOutputValidationViolations{} violations of the coupled output-factor equalities. \\
Agreement & \FinalPcpAgreementInstances{} \code{pcp-3-3-random} instances & \FinalPcpAgreementSameResult{}/\FinalPcpAgreementInstances{} results agree with the configuration without PCP analyses; \FinalPcpAgreementDisagreements{} disagreements. \\
\bottomrule
\end{tabular}
\caption{Checks of the necessary conditions used by factor flow.}
\label{tab:supp-soundness-checks}
\end{table}

\medskip
\noindent
The agreement row uses \code{pcp-3-3-random}, whereas the PCP coverage gain comes from \code{pcp-3-4-hard}.  The selector-flow and output-factor rows check Lemma~\ref{lem:supp-canonical-factor-counts} and Equation~\eqref{eq:supp-output-balance} on known solutions.

\paragraph{Structural reconstruction and arithmetic replay.}
As reported in RQ3, \code{full} and \code{no-parikh} solve the same 254 hard PCP instances.  Under \code{no-parikh}, we exported the exact order-four QF\_LIA goal used by factor flow for each instance.  An independent structural audit reconstructed all 254 arithmetic systems directly from the source tiles and matched every exported encoding (111,041 constraints in total, including 27,415 nonzero output-factor coefficients, with five synthetic corruption controls all detected).  Both Z3 and cvc5 returned \unsat on all 254 exported QF\_LIA goals with zero disagreements.  Necessity of the encoding follows from Proposition~\ref{prop:supp-factor-order-refinement}.

\subsection{RQ3: Contributions and Interactions of Analyses}

The ablation variants disable the named analysis.  \code{no-factor} removes factor flow; \code{no-parikh}, character-count abstraction; \code{no-witness}, bounded concrete instantiations; and \code{no-path}, path relations.  \code{no-local} disables guarded local-lemma generation.  Exact fixed-point and duplicate rewrites remain common to all \tool configurations.  The combined ablation disables both PCP abstractions.

\begin{table}[H]
\centering
\footnotesize
\setlength{\tabcolsep}{5pt}
\begin{tabular}{@{}lrrr@{}}
\toprule
Configuration & SAT & UNSAT & Solved \\
\midrule
\AblationDetailRows
\bottomrule
\end{tabular}
\caption{Solved formulas for the full system and its ablation variants.}
\label{tab:supp-ablation-outcomes}
\end{table}

\begin{table}[H]
\centering
\footnotesize
\setlength{\tabcolsep}{4pt}
\begin{tabular}{@{}lrr@{}}
\toprule
Ablation variant & Common & Time \(\Delta\) (s) \\
\midrule
\AblationCommonTimingRows
\bottomrule
\end{tabular}
\caption{Mean paired runtime differences (Disabled minus Full) on formulas solved with the same verdict by the full system and each ablation variant.}
\label{tab:supp-ablation-timing}
\end{table}

\paragraph{Sensitivity to witness ordering and factor order.}
On all \EvalTotal{} instances, replacing interaction-priority witness ordering (888 \sat) with traversal order solves 879 \sat instances, and five random seeds solve 879--886 \sat instances (seeds 101, 104729, 17, 20261027, and 2027 solve 886, 884, 883, 884, and 879 \sat, respectively).  On the 1,000 SMT-LIB PCP formulas, varying the factor-flow order \(k\) yields monotonically increasing \unsat coverage: 514 (\(k=1\)), 625 (\(k=2\)), 713 (\(k=3\)), 754 (\(k=4\)), and 786 (\(k=5\)).  Moving from \(k=4\) to \(k=5\) adds 32 \unsat verdicts while increasing mean runtime on the 754 jointly solved instances by 25.0\% (from 0.346~s to 0.432~s).

\subsection{Scope and Limitations}

The results cover the fixed population of \EvalTotal{} formulas and the \EvalTimeout-second resource limit.  The Split set contains fixed-index, quantifier-free formulas, the factor order is fixed at \(k=4\), witness enumeration is bounded, and each auxiliary call receives two seconds.  The main comparison uses one run per solver--formula pair. Its timing summaries describe the recorded runs on the stated solved sets.

\end{document}